\documentclass{article}

\usepackage[preprint]{neurips_2026}

\usepackage[utf8]{inputenc}
\usepackage[T1]{fontenc}
\usepackage{hyperref}
\usepackage{url}
\usepackage{booktabs}
\usepackage{amsfonts}
\usepackage{amsmath}
\usepackage{nicefrac}
\usepackage{microtype}
\usepackage{xcolor}
\usepackage{graphicx}
\usepackage{multirow}
\usepackage{makecell}
\usepackage{enumitem}
\usepackage{listings}
\usepackage{tikz}
\usetikzlibrary{arrows.meta,positioning,shapes.geometric,calc}
\usepackage[capitalize,noabbrev]{cleveref}

\newcommand{\skill}{\textsc{academic-literature}}
\newcommand{\dsflash}{\texttt{deepseek-v4.1-flash}}
\newcommand{\opus}{\texttt{claude-opus-5.5}}
\newcommand{\mainjudge}{\texttt{Qwen3.5-397B-A17B}}
\newcommand{\xjudge}{\texttt{qwen3.8-flash}}
\newcommand{\BSC}{\textsc{bsc}}
\newcommand{\TSQ}{\textsc{tsq}}
\newcommand{\HDQ}{\textsc{hdq}}
\newcommand{\MAR}{\textsc{mar}}

\newcommand{\SkillFullTotalM}{4.38}
\newcommand{\SkillFullTotalSdM}{0.030}
\newcommand{\SkillFullTotalCsM}{4.41}
\newcommand{\SkillFullTotalNoncsM}{4.32}

\newcommand{\dSkillAbsM}{0.11}
\newcommand{\dSkillAbsLoM}{0.00}
\newcommand{\dSkillAbsHiM}{0.23}

\newcommand{\dSkillAbsBSCM}{\ensuremath{-}0.08}
\newcommand{\dSkillAbsTSQM}{+0.20}
\newcommand{\dSkillAbsHDQM}{+0.31}

\newcommand{\dNaiveOwnM}{0.76}
\newcommand{\dNaiveOwnLoM}{0.64}
\newcommand{\dNaiveOwnHiM}{0.86}
\newcommand{\dNaiveOwnWinsM}{29}

\newcommand{\dNaiveOwnNM}{30}

\newcommand{\dNaivePoolM}{0.46}
\newcommand{\dNaivePoolLoM}{0.36}
\newcommand{\dNaivePoolHiM}{0.56}
\newcommand{\dNaivePoolWinsM}{30}

\newcommand{\dNaivePoolNM}{30}
\newcommand{\dNaivePoolRunWinsM}{79}
\newcommand{\dNaivePoolRunPairsM}{90}
\newcommand{\dNaivePoolBSCM}{+0.10}
\newcommand{\dNaivePoolTSQM}{+0.54}
\newcommand{\dNaivePoolHDQM}{+0.90}

\newcommand{\SkillFullTotalX}{4.32}
\newcommand{\SkillFullTotalSdX}{0.034}

\newcommand{\dSkillAbsX}{\ensuremath{-}0.06}
\newcommand{\dSkillAbsLoX}{\ensuremath{-}0.12}
\newcommand{\dSkillAbsHiX}{0.01}

\newcommand{\dSkillAbsBSCX}{\ensuremath{-}0.18}
\newcommand{\dSkillAbsTSQX}{+0.01}
\newcommand{\dSkillAbsHDQX}{+0.12}

\newcommand{\dNaiveOwnX}{0.76}

\newcommand{\dNaiveOwnWinsX}{30}

\newcommand{\dNaiveOwnNX}{30}

\newcommand{\dNaivePoolX}{0.41}
\newcommand{\dNaivePoolLoX}{0.30}
\newcommand{\dNaivePoolHiX}{0.51}
\newcommand{\dNaivePoolWinsX}{28}

\newcommand{\dNaivePoolNX}{30}
\newcommand{\dNaivePoolRunWinsX}{80}
\newcommand{\dNaivePoolRunPairsX}{90}

\newcommand{\rejudgeRM}{0.24}
\newcommand{\rejudgeAbsM}{0.21}
\newcommand{\rejudgeMeanM}{0.01}
\newcommand{\judgeSdM}{0.15}
\newcommand{\genSdM}{0.22}
\newcommand{\genPureSdM}{0.16}
\newcommand{\rejudgeRX}{0.32}
\newcommand{\rejudgeAbsX}{0.14}
\newcommand{\rejudgeMeanX}{0.04}

\newcommand{\crossRMin}{\ensuremath{-}0.12}
\newcommand{\crossRMax}{0.57}
\newcommand{\refsSkillFull}{46}
\newcommand{\wordsSkillFull}{8{,}155}
\newcommand{\covCsSkillFull}{81}
\newcommand{\covNoncsSkillFull}{36}
\newcommand{\refsSkillAbs}{65}

\newcommand{\refsNaivePool}{136}
\newcommand{\wordsNaivePool}{4{,}432}

\newcommand{\absSupportM}{+0.01}
\newcommand{\absFaithM}{\ensuremath{-}0.01}
\newcommand{\absSynthM}{\ensuremath{-}0.09}
\newcommand{\absBalanceM}{\ensuremath{-}0.22}
\newcommand{\geSkillFullNM}{20}
\newcommand{\geSkillFullTotalM}{4.43}

\newcommand{\geNaivePoolNM}{27}
\newcommand{\geNaivePoolTotalM}{3.92}

\newcommand{\geNaiveOwnNM}{6}

\newcommand{\absBalanceX}{\ensuremath{-}0.24}

\newcommand{\nLowCards}{112}
\newcommand{\nRubricViol}{17}
\newcommand{\nRetried}{22}
\newcommand{\nRetriedTwo}{19}
\newcommand{\nRetriedMore}{3}
\newcommand{\maxAttemptsUsed}{5}

\newcommand{\refsSkillFullRthree}{51}
\newcommand{\costFull}{0.64}
\newcommand{\wallFull}{28}
\newcommand{\fullShareMin}{66}
\newcommand{\fullShareMax}{72}
\newcommand{\costAbs}{0.22}
\newcommand{\wallAbs}{14}

\newcommand{\cSevenSessions}{120}
\newcommand{\cSevenEntries}{6{,}380}
\newcommand{\cSevenLoggedPass}{113}
\newcommand{\cSevenHidden}{7}
\newcommand{\cSevenRecheckPass}{120}

\newcommand{\cSevenFlagged}{12}

\newcommand{\lmTotalM}{4.25}
\newcommand{\lmDiffM}{+0.14}
\newcommand{\lmLoM}{0.04}
\newcommand{\lmHiM}{0.24}
\newcommand{\lmWinsM}{19}
\newcommand{\lmNM}{30}
\newcommand{\lmBscM}{+0.06}
\newcommand{\lmTsqM}{+0.03}
\newcommand{\lmHdqM}{+0.15}
\newcommand{\lmMarM}{+0.31}
\newcommand{\lmCloseM}{71}
\newcommand{\lmTotalX}{4.16}
\newcommand{\lmDiffX}{+0.16}
\newcommand{\lmLoX}{0.10}
\newcommand{\lmHiX}{0.22}
\newcommand{\lmWinsX}{26}
\newcommand{\lmNX}{30}
\newcommand{\lmBscX}{$-$0.01}
\newcommand{\lmTsqX}{+0.16}
\newcommand{\lmHdqX}{+0.27}
\newcommand{\lmMarX}{+0.23}
\newcommand{\lmCloseX}{60}
\newcommand{\lmWordsSkill}{7{,}678}
\newcommand{\lmWordsPool}{3{,}707}
\newcommand{\lmWordsPoolLong}{6{,}882}
\newcommand{\lmRatioMed}{0.93}
\newcommand{\lmRatioMin}{0.87}
\newcommand{\lmRatioMax}{0.98}
\newcommand{\lmFigTabSkill}{3.67}
\newcommand{\lmFigTabPoolLong}{1.00}
\newcommand{\lmRefPresSkill}{3.73}
\newcommand{\lmRefPresPoolLong}{5.00}
\newcommand{\lmNoFigM}{$-$0.03}
\newcommand{\lmNoFigLoM}{$-$0.13}
\newcommand{\lmNoFigHiM}{0.07}
\newcommand{\lmNoFigRefM}{+0.05}
\newcommand{\lmNoFigRefLoM}{$-$0.05}
\newcommand{\lmNoFigRefHiM}{0.16}
\newcommand{\poolNoFigM}{+0.31}
\newcommand{\poolNoFigLoM}{0.21}
\newcommand{\poolNoFigHiM}{0.42}

\newcommand{\lmNoFigX}{+0.04}
\newcommand{\lmNoFigLoX}{$-$0.02}
\newcommand{\lmNoFigHiX}{0.11}
\newcommand{\lmNoFigRefX}{+0.10}
\newcommand{\lmNoFigRefLoX}{0.04}
\newcommand{\lmNoFigRefHiX}{0.16}
\newcommand{\poolNoFigX}{+0.30}
\newcommand{\poolNoFigLoX}{0.20}
\newcommand{\poolNoFigHiX}{0.41}

\newcommand{\lenRMin}{0.37}
\newcommand{\lenRMax}{0.52}
\newcommand{\lenRMainOwnMin}{0.58}
\newcommand{\lenRMainOwnMax}{0.60}
\newcommand{\lenRMainPoolMin}{$-$0.02}
\newcommand{\lenRMainPoolMax}{0.19}
\newcommand{\slBjOutlineSkill}{3.48}
\newcommand{\slBjContentSkill}{5.00}
\newcommand{\slBjReferenceSkill}{4.93}

\newcommand{\slBjOutlineDOwn}{$-$1.39}

\newcommand{\slBjOutlineDOwnLo}{$-$1.56}
\newcommand{\slBjOutlineDOwnHi}{$-$1.20}

\newcommand{\slBjContentDOwn}{+0.08}

\newcommand{\slBjContentDOwnLo}{0.00}
\newcommand{\slBjContentDOwnHi}{0.20}

\newcommand{\slBjReferenceDOwn}{+0.44}

\newcommand{\slBjReferenceDOwnLo}{0.27}
\newcommand{\slBjReferenceDOwnHi}{0.62}

\newcommand{\slBjOutlineDPool}{$-$1.48}

\newcommand{\slBjOutlineDPoolLo}{$-$1.62}
\newcommand{\slBjOutlineDPoolHi}{$-$1.34}

\newcommand{\slBjOutlineDPoolL}{89}
\newcommand{\slBjContentDPool}{+0.00}

\newcommand{\slBjContentDPoolLo}{0.00}
\newcommand{\slBjContentDPoolHi}{0.00}

\newcommand{\slBjReferenceDPool}{$-$0.03}

\newcommand{\slBjReferenceDPoolLo}{$-$0.08}
\newcommand{\slBjReferenceDPoolHi}{0.03}

\newcommand{\slCjOutlineSkill}{3.64}
\newcommand{\slCjContentSkill}{5.00}
\newcommand{\slCjReferenceSkill}{2.82}

\newcommand{\slCjOutlineDOwn}{$-$0.67}

\newcommand{\slCjOutlineDOwnLo}{$-$0.84}
\newcommand{\slCjOutlineDOwnHi}{$-$0.48}

\newcommand{\slCjContentDOwn}{+0.32}

\newcommand{\slCjContentDOwnLo}{0.19}
\newcommand{\slCjContentDOwnHi}{0.47}

\newcommand{\slCjReferenceDOwn}{$-$0.37}

\newcommand{\slCjReferenceDOwnLo}{$-$0.62}
\newcommand{\slCjReferenceDOwnHi}{$-$0.12}

\newcommand{\slCjOutlineDPool}{$-$0.77}

\newcommand{\slCjOutlineDPoolLo}{$-$0.92}
\newcommand{\slCjOutlineDPoolHi}{$-$0.63}

\newcommand{\slCjContentDPool}{+0.07}

\newcommand{\slCjContentDPoolLo}{0.01}
\newcommand{\slCjContentDPoolHi}{0.15}

\newcommand{\slCjReferenceDPool}{$-$0.54}

\newcommand{\slCjReferenceDPoolLo}{$-$0.73}
\newcommand{\slCjReferenceDPoolHi}{$-$0.34}

\newcommand{\slDrOutlineSkill}{2.40}
\newcommand{\slDrContentSkill}{4.91}
\newcommand{\slDrReferenceSkill}{3.64}

\newcommand{\slDrOutlineDOwn}{$-$0.91}

\newcommand{\slDrOutlineDOwnLo}{$-$1.08}
\newcommand{\slDrOutlineDOwnHi}{$-$0.74}

\newcommand{\slDrContentDOwn}{+0.59}

\newcommand{\slDrContentDOwnLo}{0.48}
\newcommand{\slDrContentDOwnHi}{0.72}

\newcommand{\slDrReferenceDOwn}{+0.49}

\newcommand{\slDrReferenceDOwnLo}{0.33}
\newcommand{\slDrReferenceDOwnHi}{0.64}

\newcommand{\slDrOutlineDPool}{$-$1.11}

\newcommand{\slDrOutlineDPoolLo}{$-$1.28}
\newcommand{\slDrOutlineDPoolHi}{$-$0.93}

\newcommand{\slDrContentDPool}{+0.18}

\newcommand{\slDrContentDPoolLo}{0.15}
\newcommand{\slDrContentDPoolHi}{0.21}
\newcommand{\slDrContentDPoolW}{87}

\newcommand{\slDrReferenceDPool}{$-$0.31}

\newcommand{\slDrReferenceDPoolLo}{$-$0.40}
\newcommand{\slDrReferenceDPoolHi}{$-$0.21}

\newcommand{\slBjReferenceSurveyForge}{2.56}

\newcommand{\slLeakGemini}{87}
\newcommand{\slLeakQwen}{8}
\newcommand{\slNoteVenueSkill}{98}
\newcommand{\slNoteVenuePool}{11}
\newcommand{\slNoteVenueOwn}{8}
\newcommand{\slAuditRuns}{100}
\newcommand{\slAuditCited}{0}
\newcommand{\slAuditFiltered}{31}
\newcommand{\slAuditBlocked}{1}
\newcommand{\slVenueMissSkill}{59}
\newcommand{\slVenueMissPool}{60}

\newcommand{\sbQContentDOwn}{+0.35}
\newcommand{\sbQContentDOwnLo}{0.21}
\newcommand{\sbQContentDOwnHi}{0.51}

\newcommand{\sbQOutlineDOwn}{$-$0.49}
\newcommand{\sbQOutlineDOwnLo}{$-$0.66}
\newcommand{\sbQOutlineDOwnHi}{$-$0.31}

\newcommand{\sbQContentDPool}{+0.06}
\newcommand{\sbQContentDPoolLo}{$-$0.01}
\newcommand{\sbQContentDPoolHi}{0.15}

\newcommand{\sbQOutlineDPool}{$-$0.74}
\newcommand{\sbQOutlineDPoolLo}{$-$0.96}
\newcommand{\sbQOutlineDPoolHi}{$-$0.51}

\newcommand{\sbGContentDOwn}{$-$0.13}
\newcommand{\sbGContentDOwnLo}{$-$0.24}
\newcommand{\sbGContentDOwnHi}{$-$0.02}

\newcommand{\sbGOutlineDOwn}{$-$0.70}
\newcommand{\sbGOutlineDOwnLo}{$-$0.86}
\newcommand{\sbGOutlineDOwnHi}{$-$0.51}

\newcommand{\sbGContentDPool}{$-$0.30}
\newcommand{\sbGContentDPoolLo}{$-$0.41}
\newcommand{\sbGContentDPoolHi}{$-$0.18}

\newcommand{\sbGOutlineDPool}{$-$0.96}
\newcommand{\sbGOutlineDPoolLo}{$-$1.17}
\newcommand{\sbGOutlineDPoolHi}{$-$0.73}

\newcommand{\ciSkillDef}{8.0}
\newcommand{\ciSkillVer}{91.8}
\newcommand{\ciSkillMeta}{3.3}
\newcommand{\ciSkillNF}{4.7}

\newcommand{\ciSkillChecked}{1140}
\newcommand{\ciNoRagDef}{14.3}
\newcommand{\ciNoRagVer}{85.2}
\newcommand{\ciNoRagMeta}{7.6}
\newcommand{\ciNoRagNF}{6.1}

\newcommand{\ciNoRagChecked}{1157}
\newcommand{\ciPoolFreeDef}{10.5}
\newcommand{\ciPoolFreeVer}{89.3}
\newcommand{\ciPoolFreeMeta}{1.3}
\newcommand{\ciPoolFreeNF}{9.2}

\newcommand{\ciPoolFreeChecked}{1200}
\newcommand{\ciDNoRag}{$-$6.3}
\newcommand{\ciDNoRagLo}{$-$10.3}
\newcommand{\ciDNoRagHi}{$-$2.2}
\newcommand{\ciDNoRagW}{22}

\newcommand{\ciDPoolFree}{$-$2.5}
\newcommand{\ciDPoolFreeLo}{$-$4.9}
\newcommand{\ciDPoolFreeHi}{$-$0.1}

\newcommand{\ciVerOneNoRag}{$-$3.7}
\newcommand{\ciVerOneNoRagLo}{$-$7.3}
\newcommand{\ciVerOneNoRagHi}{+0.2}
\newcommand{\ciVerOnePoolFree}{$-$0.2}

\newcommand{\ciVerTwoNoRag}{$-$5.2}
\newcommand{\ciVerTwoNoRagLo}{$-$9.0}
\newcommand{\ciVerTwoNoRagHi}{$-$1.4}
\newcommand{\ciVerTwoPoolFree}{$-$1.5}

\newcommand{\ciVerThreeNoRag}{$-$6.3}
\newcommand{\ciVerThreeNoRagLo}{$-$10.3}
\newcommand{\ciVerThreeNoRagHi}{$-$2.2}
\newcommand{\ciVerThreePoolFree}{$-$2.5}

\newcommand{\auditNF}{40}
\newcommand{\auditNFExist}{36}

\newcommand{\auditVer}{20}
\newcommand{\auditMeta}{20}

\newcommand{\cThreeCorrSkill}{1.4}
\newcommand{\cThreeGoneSkill}{0.0}
\newcommand{\cThreeFieldSkill}{1.4}
\newcommand{\cThreeMetaTrueSkill}{9}
\newcommand{\cThreeMetaNSkill}{25}
\newcommand{\cThreeNFExistSkill}{24}
\newcommand{\cThreeNFNSkill}{24}
\newcommand{\cThreeCorrNoRag}{7.8}
\newcommand{\cThreeGoneNoRag}{0.3}
\newcommand{\cThreeFieldNoRag}{7.6}
\newcommand{\cThreeMetaTrueNoRag}{20}
\newcommand{\cThreeMetaNNoRag}{25}
\newcommand{\cThreeNFExistNoRag}{24}
\newcommand{\cThreeNFNNoRag}{25}
\newcommand{\cThreeCorrPoolFree}{1.4}
\newcommand{\cThreeGonePoolFree}{0.8}
\newcommand{\cThreeFieldPoolFree}{0.7}
\newcommand{\cThreeMetaTruePoolFree}{8}
\newcommand{\cThreeMetaNPoolFree}{16}
\newcommand{\cThreeNFExistPoolFree}{22}
\newcommand{\cThreeNFNPoolFree}{24}
\newcommand{\cThreeDNoRag}{$-$6.4}
\newcommand{\cThreeDNoRagLo}{$-$9.2}
\newcommand{\cThreeDNoRagHi}{$-$4.1}
\newcommand{\cThreeDPoolFree}{$-$0.1}
\newcommand{\cThreeDPoolFreeLo}{$-$1.6}
\newcommand{\cThreeDPoolFreeHi}{1.4}

\newcommand{\cThreeFPoolFree}{+0.7}
\newcommand{\cThreeFPoolFreeLo}{$-$0.2}
\newcommand{\cThreeFPoolFreeHi}{1.8}

\newcommand{\cThreeVerN}{75}
\newcommand{\cThreeVerUpper}{4.9}
\newcommand{\cThreeItems}{216}

\newcommand{\cFourNums}{229}
\newcommand{\cFourInCited}{97.7}
\newcommand{\cFourOther}{0.7}
\newcommand{\cFourNone}{0.3}
\newcommand{\cFourNoFile}{1.4}
\newcommand{\cFourWarn}{23.9}
\newcommand{\cFourWarnNoId}{19.8}
\newcommand{\cFourWarnFig}{2.1}
\newcommand{\cFourDensSkill}{37}
\newcommand{\cFourDensPool}{0.8}
\newcommand{\cFourZeroPool}{16}
\newcommand{\cFourPerKSkill}{36}
\newcommand{\cFourPerKPool}{0.8}
\newcommand{\cFourClaimsSkill}{60}
\newcommand{\cFourFullSkill}{57}

\newcommand{\cFourErrSkill}{7}
\newcommand{\cFourErrPctSkill}{12}
\newcommand{\cFourErrLoSkill}{6}
\newcommand{\cFourErrHiSkill}{22}
\newcommand{\cFourNumsCheckedSkill}{207}
\newcommand{\cFourNumsMisSkill}{10}
\newcommand{\cFourNumsAbsSkill}{1}
\newcommand{\cFourClaimsPool}{22}

\newcommand{\cFourVerifPool}{18}

\newcommand{\cFourErrLoPool}{0}
\newcommand{\cFourErrHiPool}{18}

\newcommand{\opusAM}{4.56}
\newcommand{\opusDsAM}{4.15}
\newcommand{\opusBM}{4.19}
\newcommand{\opusDsBM}{4.38}
\newcommand{\balRM}{0.34}
\newcommand{\balFullRM}{0.34}
\newcommand{\balAbsRM}{0.21}
\newcommand{\opusAX}{4.44}
\newcommand{\opusDsAX}{4.38}
\newcommand{\opusBX}{4.06}
\newcommand{\opusDsBX}{4.40}
\newcommand{\balRX}{0.24}
\newcommand{\balFullRX}{0.31}
\newcommand{\balAbsRX}{$-$0.04}
\newcommand{\balN}{120}
\newcommand{\balFullN}{90}
\newcommand{\balAbsN}{30}
\newcommand{\covBscRM}{0.18}
\newcommand{\covBscRX}{0.33}
\newcommand{\covBscN}{90}
\newcommand{\wallMaxAll}{64}
\newcommand{\cSixSplitBj}{+0.33}

\newcommand{\cSixSplitBjLo}{$-$0.03}
\newcommand{\cSixSplitBjHi}{0.70}
\newcommand{\cSixVThreeBj}{+1.48}

\newcommand{\cSixVThreeBjLo}{1.15}
\newcommand{\cSixVThreeBjHi}{1.80}
\newcommand{\cSixFlatBj}{+0.03}

\newcommand{\cSixFlatBjLo}{0.00}
\newcommand{\cSixFlatBjHi}{0.08}
\newcommand{\cSixShareBj}{22}
\newcommand{\cSixSplitCj}{$-$0.50}

\newcommand{\cSixSplitCjLo}{$-$0.90}
\newcommand{\cSixSplitCjHi}{$-$0.10}
\newcommand{\cSixVThreeCj}{+0.80}

\newcommand{\cSixVThreeCjLo}{0.45}
\newcommand{\cSixVThreeCjHi}{1.10}
\newcommand{\cSixFlatCj}{$-$0.15}

\newcommand{\cSixFlatCjLo}{$-$0.45}
\newcommand{\cSixFlatCjHi}{0.15}

\newcommand{\cSixSplitDr}{+0.40}

\newcommand{\cSixSplitDrLo}{0.15}
\newcommand{\cSixSplitDrHi}{0.64}
\newcommand{\cSixVThreeDr}{+1.62}

\newcommand{\cSixVThreeDrLo}{1.28}
\newcommand{\cSixVThreeDrHi}{1.92}
\newcommand{\cSixFlatDr}{$-$1.26}
\newcommand{\cSixFlatDrAbs}{1.26}
\newcommand{\cSixFlatDrLo}{$-$1.55}
\newcommand{\cSixFlatDrHi}{$-$0.99}
\newcommand{\cSixShareDr}{25}
\newcommand{\cSixHthreeSplit}{44}
\newcommand{\cSixHthreeVThree}{18}
\newcommand{\cEightDM}{+0.01}
\newcommand{\cEightDLoM}{$-$0.07}
\newcommand{\cEightDHiM}{0.10}
\newcommand{\cEightNoFigM}{$-$0.15}
\newcommand{\cEightNoFigLoM}{$-$0.23}
\newcommand{\cEightNoFigHiM}{$-$0.05}

\newcommand{\cEightNoSkillTotalM}{4.37}

\newcommand{\cEightTsqM}{$-$0.19}
\newcommand{\cEightTsqLoM}{$-$0.32}
\newcommand{\cEightTsqHiM}{$-$0.05}

\newcommand{\cEightDX}{+0.07}
\newcommand{\cEightDLoX}{0.01}
\newcommand{\cEightDHiX}{0.15}
\newcommand{\cEightNoFigX}{$-$0.04}
\newcommand{\cEightNoFigLoX}{$-$0.11}
\newcommand{\cEightNoFigHiX}{0.04}

\newcommand{\cEightHdqX}{+0.20}
\newcommand{\cEightHdqLoX}{0.07}
\newcommand{\cEightHdqHiX}{0.35}

\newcommand{\cEightWordsNoSkill}{6{,}384}
\newcommand{\cEightWordsSkill}{7{,}678}
\newcommand{\cEightVerSkill}{8.0}
\newcommand{\cEightVerNoSkill}{12.3}
\newcommand{\cEightVerD}{$-$4.3}
\newcommand{\cEightVerLo}{$-$9.9}
\newcommand{\cEightVerHi}{0.9}
\newcommand{\cEightCorrSkill}{1.4}
\newcommand{\cEightCorrNoSkill}{5.4}
\newcommand{\cEightCorrD}{$-$4.1}
\newcommand{\cEightCorrLo}{$-$7.2}
\newcommand{\cEightCorrHi}{$-$1.5}
\newcommand{\cEightGoneNoSkill}{0.6}
\newcommand{\cEightAuditNFGone}{2}
\newcommand{\cEightAuditNFN}{25}

\newcommand{\cEightAuditVerN}{25}
\newcommand{\cEightAuditMetaTrue}{15}
\newcommand{\cEightAuditMetaN}{25}
\newcommand{\cEightAuditNFExist}{23}
\newcommand{\ciNoSkillChecked}{1199}
\newcommand{\ciNoSkillVer}{87.7}
\newcommand{\ciNoSkillMeta}{4.3}
\newcommand{\ciNoSkillNF}{8.0}
\newcommand{\cEightGoneLo}{0.2}
\newcommand{\cEightGoneHi}{2.0}
\newcommand{\cEightGoneSkillHi}{0.7}
\newcommand{\cEightGoneSkillN}{24}
\newcommand{\cEightFisherP}{0.49}
\newcommand{\cEightRetried}{6}
\newcommand{\cEightMaxAttempt}{5}
\newcommand{\nElevenSkillGenFirst}{2026-09-29}
\newcommand{\nElevenSkillGenLast}{2026-09-30}
\newcommand{\nElevenSkillJudged}{2026-09-30}
\newcommand{\nElevenPoolLongJudged}{2026-10-02}
\newcommand{\nElevenNoSkillDate}{2026-10-07}
\newcommand{\nElevenCCVersion}{2.1.284}
\newcommand{\nElevenFTSessions}{4}
\newcommand{\nElevenFTPapers}{33}
\newcommand{\nElevenFTMax}{27}
\newcommand{\nElevenFTWeb}{30}
\newcommand{\nElevenFTPdf}{3}
\newcommand{\srTraces}{192}
\newcommand{\srFail}{84}
\newcommand{\srPass}{108}
\newcommand{\srPosClusters}{31}
\newcommand{\srNegClusters}{22}

\newcommand{\srNegRejected}{3}
\newcommand{\srNegProps}{26}
\newcommand{\srSeedBytes}{48{,}237}
\newcommand{\srMergedBytes}{13{,}499}
\newcommand{\hoDas}{6}
\newcommand{\hoSl}{20}
\newcommand{\hoSb}{4}
\newcommand{\hoVTwoBjOutline}{+1.45}
\newcommand{\hoVTwoBjOutlineLo}{1.10}
\newcommand{\hoVTwoBjOutlineHi}{1.80}

\newcommand{\hoVTwoCjOutline}{+0.75}

\newcommand{\hoVTwoCjReference}{$-$0.40}
\newcommand{\hoVTwoCjReferenceLo}{$-$0.80}
\newcommand{\hoVTwoCjReferenceHi}{$-$0.05}

\newcommand{\hoVTwoDrOutline}{+1.54}

\newcommand{\hoVThreeBjOutline}{+1.48}
\newcommand{\hoVThreeBjOutlineLo}{1.15}
\newcommand{\hoVThreeBjOutlineHi}{1.80}

\newcommand{\hoVThreeCjOutline}{+0.80}
\newcommand{\hoVThreeCjOutlineLo}{0.45}
\newcommand{\hoVThreeCjOutlineHi}{1.10}

\newcommand{\hoVThreeCjReference}{+0.90}
\newcommand{\hoVThreeCjReferenceLo}{0.55}
\newcommand{\hoVThreeCjReferenceHi}{1.25}

\newcommand{\hoVThreeDrOutline}{+1.62}
\newcommand{\hoVThreeDrOutlineLo}{1.28}
\newcommand{\hoVThreeDrOutlineHi}{1.92}

\newcommand{\hoVThreeDasTotalM}{+0.21}
\newcommand{\hoVThreeDasTotalX}{+0.05}
\newcommand{\hoVThreeHthree}{18.8}

\newcommand{\hoVThreeOutlineMd}{29}

\newcommand{\hoVOneHthree}{3.0}
\newcommand{\hoVOneTldr}{29}

\newcommand{\hoN}{30}
\newcommand{\hoVThreeFill}{30}
\newcommand{\hoVTwoThreeCjRef}{+1.30}
\newcommand{\hoVTwoThreeCjRefLo}{1.00}
\newcommand{\hoVTwoThreeCjRefHi}{1.60}
\newcommand{\hoVTwoThreeDrRef}{+0.32}

\newcommand{\haBjOutlineVThreeOwn}{+0.10}
\newcommand{\haBjOutlineVThreeOwnLo}{0.00}
\newcommand{\haBjOutlineVThreeOwnHi}{0.23}
\newcommand{\haBjOutlineVThreePool}{+0.03}
\newcommand{\haBjOutlineVThreePoolLo}{$-$0.08}
\newcommand{\haBjOutlineVThreePoolHi}{0.15}
\newcommand{\haBjOutlineVOneOwn}{$-$1.38}
\newcommand{\haBjOutlineVOneOwnLo}{$-$1.70}
\newcommand{\haBjOutlineVOneOwnHi}{$-$1.05}
\newcommand{\haBjOutlineVOnePool}{$-$1.45}
\newcommand{\haBjOutlineVOnePoolLo}{$-$1.78}
\newcommand{\haBjOutlineVOnePoolHi}{$-$1.13}

\newcommand{\haCjOutlineVThreeOwn}{+0.15}
\newcommand{\haCjOutlineVThreeOwnLo}{$-$0.05}
\newcommand{\haCjOutlineVThreeOwnHi}{0.35}
\newcommand{\haCjOutlineVThreePool}{$-$0.15}
\newcommand{\haCjOutlineVThreePoolLo}{$-$0.45}
\newcommand{\haCjOutlineVThreePoolHi}{0.15}
\newcommand{\haCjOutlineVOneOwn}{$-$0.65}
\newcommand{\haCjOutlineVOneOwnLo}{$-$1.00}
\newcommand{\haCjOutlineVOneOwnHi}{$-$0.30}
\newcommand{\haCjOutlineVOnePool}{$-$0.95}
\newcommand{\haCjOutlineVOnePoolLo}{$-$1.25}
\newcommand{\haCjOutlineVOnePoolHi}{$-$0.65}

\newcommand{\haCjReferenceVThreeOwn}{+0.35}
\newcommand{\haCjReferenceVThreeOwnLo}{$-$0.10}
\newcommand{\haCjReferenceVThreeOwnHi}{0.85}
\newcommand{\haCjReferenceVThreePool}{+0.70}
\newcommand{\haCjReferenceVThreePoolLo}{0.30}
\newcommand{\haCjReferenceVThreePoolHi}{1.05}
\newcommand{\haCjReferenceVOneOwn}{$-$0.55}
\newcommand{\haCjReferenceVOneOwnLo}{$-$1.15}
\newcommand{\haCjReferenceVOneOwnHi}{0.10}
\newcommand{\haCjReferenceVOnePool}{$-$0.20}
\newcommand{\haCjReferenceVOnePoolLo}{$-$0.55}
\newcommand{\haCjReferenceVOnePoolHi}{0.15}
\newcommand{\haDrOutlineVThreeOwn}{+0.71}
\newcommand{\haDrOutlineVThreeOwnLo}{0.32}
\newcommand{\haDrOutlineVThreeOwnHi}{1.11}
\newcommand{\haDrOutlineVThreePool}{+0.81}
\newcommand{\haDrOutlineVThreePoolLo}{0.39}
\newcommand{\haDrOutlineVThreePoolHi}{1.24}
\newcommand{\haDrOutlineVOneOwn}{$-$0.91}
\newcommand{\haDrOutlineVOneOwnLo}{$-$1.27}
\newcommand{\haDrOutlineVOneOwnHi}{$-$0.57}
\newcommand{\haDrOutlineVOnePool}{$-$0.81}
\newcommand{\haDrOutlineVOnePoolLo}{$-$1.29}
\newcommand{\haDrOutlineVOnePoolHi}{$-$0.30}
\newcommand{\haDrContentVThreeOwn}{+0.47}
\newcommand{\haDrContentVThreeOwnLo}{0.31}
\newcommand{\haDrContentVThreeOwnHi}{0.66}
\newcommand{\haDrContentVThreePool}{+0.19}
\newcommand{\haDrContentVThreePoolLo}{0.13}
\newcommand{\haDrContentVThreePoolHi}{0.25}
\newcommand{\haDrContentVOneOwn}{+0.49}
\newcommand{\haDrContentVOneOwnLo}{0.32}
\newcommand{\haDrContentVOneOwnHi}{0.69}
\newcommand{\haDrContentVOnePool}{+0.21}
\newcommand{\haDrContentVOnePoolLo}{0.15}
\newcommand{\haDrContentVOnePoolHi}{0.27}
\newcommand{\haDrReferenceVThreeOwn}{+0.45}
\newcommand{\haDrReferenceVThreeOwnLo}{0.15}
\newcommand{\haDrReferenceVThreeOwnHi}{0.73}
\newcommand{\haDrReferenceVThreePool}{$-$0.18}
\newcommand{\haDrReferenceVThreePoolLo}{$-$0.43}
\newcommand{\haDrReferenceVThreePoolHi}{0.05}
\newcommand{\haDrReferenceVOneOwn}{+0.20}
\newcommand{\haDrReferenceVOneOwnLo}{$-$0.10}
\newcommand{\haDrReferenceVOneOwnHi}{0.51}
\newcommand{\haDrReferenceVOnePool}{$-$0.43}
\newcommand{\haDrReferenceVOnePoolLo}{$-$0.67}
\newcommand{\haDrReferenceVOnePoolHi}{$-$0.19}

\newcommand{\haDasMVThreePoolLong}{+0.33}
\newcommand{\haDasMVThreePoolLongW}{5}

\newcommand{\haDasMVOnePoolLong}{+0.13}

\newcommand{\haDasXVThreePoolLong}{+0.10}
\newcommand{\haDasXVThreePoolLongW}{3}

\newcommand{\hbN}{26}
\newcommand{\hbDefVThree}{9.5}
\newcommand{\hbDefVOne}{9.6}

\newcommand{\hbMetaVThree}{2.9}
\newcommand{\hbMetaVOne}{4.3}
\newcommand{\hbMetaD}{$-$1.41}
\newcommand{\hbMetaLo}{$-$2.79}
\newcommand{\hbMetaHi}{$-$0.04}
\newcommand{\hbNFVThree}{6.6}
\newcommand{\hbNFVOne}{5.2}

\newcommand{\vOneHoCost}{0.54}
\newcommand{\vOneHoWall}{37}
\newcommand{\hoVOneVenueNASl}{59}
\newcommand{\hoVTwoVenueNASl}{64}
\newcommand{\hoVThreeVenueNASl}{11}

\newcommand{\haSbOutline}{4.56 vs 4.67, 4.44 vs 4.89, 4.94 vs 4.56, 4.83 vs 4.78}
\newcommand{\haSbBelow}{2}
\newcommand{\fillDryBefore}{64}
\newcommand{\fillDryAfter}{12}
\newcommand{\fillDryTitleMatches}{209}
\newcommand{\fillDryDoubtful}{1}
\newcommand{\fillDryConsistent}{162}
\newcommand{\fillDryInconsistent}{6}
\newcommand{\fillDryUnmapped}{41}
\newcommand{\lmRetried}{2}
\newcommand{\vThreeCost}{0.51}
\newcommand{\vThreeWall}{34}
\newcommand{\smNewItOne}{12 / 11 / 11}
\newcommand{\smWallOne}{66--87}
\newcommand{\smOldItOne}{5 / 4 / 4}
\newcommand{\smNewItTwo}{13 / 13 / 12}
\newcommand{\smChecks}{13}
\newcommand{\smWallTwo}{52--64}

\newcommand{\smCoreFullOne}{40/45, 12/40, 8/41}
\newcommand{\smCoreFullTwo}{38/43, 34/40, 34/46}
\newcommand{\smVThreeWords}{6{,}610}
\newcommand{\smVThreeRefs}{38}
\newcommand{\smHumanWords}{12{,}670}
\newcommand{\smHumanRefs}{171}

\newcommand{\smSizesTwo}{16{,}989 words, 238 references; 20{,}885 words, 327 references; 26{,}485 words, 188 references}

\newcommand{\slbenchjudge}{\texttt{Qwen3-30B-A3B}}
\newcommand{\slcrossjudge}{\texttt{Qwen3.5-397B-A17B}}
\newcommand{\releaseurl}{\url{https://github.com/Lauorie/academic-literature}}

\title{Verifiable Literature Surveys with an Agent Skill:\\Evaluation on Three Benchmarks and Refinement from Its Own Traces}

\author{%
  Li Ju$^{1}$ \quad Hanyu Zhang$^{1}$ \quad Yage Geng$^{1}$ \quad Songyuan Zhang$^{1}$ \quad Yuankai Ying$^{1,2}$ \\
  Yang Shi$^{1}$ \quad Yue Zhang$^{1}$ \quad Qi Zhang$^{1,2,\dagger}$ \\[4pt]
  $^{1}$WisPaper.ai \quad $^{2}$Fudan University \\
  $^{\dagger}$Correspondence: \texttt{qz@fudan.edu.cn}
}

\begin{document}

\maketitle

\begin{abstract}
We present \skill{}, an agent skill with which a coding agent writes literature surveys whose references come from search records, not from the model.
Search results enter an append-only ledger; the model cites by opaque key; a script renders the reference list and refuses any key the ledger does not hold.
Reader sub-agents record each paper's figures in evidence files, against which the survey's numbers are checked.
We evaluate the first version on DAS-Bench, SurveyLens and SurveyBench (150 topics) against retrieval-augmented baselines that share its search service, generator and judges, and, on DAS-Bench, against the same agent without the skill. The main analyses after the first comparison were pre-registered, though this report's first version left SurveyBench out.
The skill leads the single-call baselines on DAS-Bench totals, but a baseline told to write as much closes \lmCloseX--\lmCloseM\% of its lead over the baseline given the same papers, and a study table in the skill's template accounts for most of the rest. Against the same agent without the skill its lead is \cEightDM{} (95\% CI [\cEightDLoM, \cEightDHiM]) under the main judge and \cEightDX{} ([\cEightDLoX, \cEightDHiX]) under the cross judge. Its outlines are flat, and whether its content leads depends on the judge.
What the skill measurably adds is in its references. They are defective less often than those the model writes from memory (\ciSkillDef\% against \ciNoRagDef\% by our verifier; \cThreeCorrSkill\% against \cThreeCorrNoRag\% after an exploratory audit of its labels) and than those the agent writes without the skill (\cEightCorrSkill\% against \cEightCorrNoSkill\% after the audit), and none of its audited entries was invented. A single call that writes its list from the skill's own search records does as well.
In \cFourErrPctSkill\% of its sampled numeric sentences a cited figure has the wrong meaning, an error that a number check cannot catch.
SkillRefiner then diagnoses \srTraces{} traces of the skill's own runs, and we edit the skill by hand. On held-out topics its SurveyLens outline scores rise by \hoVThreeCjOutline{} to \hoVThreeDrOutline{} points and no longer measurably trail the baselines'; headings added mechanically, with the text unchanged, earn a quarter of that gain or less.
The benchmarks' judges reward length, saturate on content and read a missing venue as poor formatting.
The skill and all evaluation and refinement scripts are available at \releaseurl{}.
\end{abstract}

\section{Introduction}
\label{sec:intro}

A literature survey is only as trustworthy as its citations.
Language models asked to write one fail in three ways that a reader cannot see from the prose: they cite papers that do not exist, they attach the wrong authors, year or page numbers to papers that do~\citep{walters2023fabrication}, and they attribute to a real paper a result it never reported.
Systems for automatic survey generation address the problem with dedicated pipelines, paper databases and multi-stage planners~\citep{wang2024autosurvey,yan2025surveyforge,liang2025surveyx,xu2026deep}.
They have fixed stages and their own retrieval components.

We take a lighter route.
\skill{} is an \emph{agent skill}: a written operating procedure plus four small scripts that a coding agent supporting Agent Skills loads on demand~\citep{anthropic2026agent}.
Its central design decision is to take the language model out of the citation path.
Search results enter an append-only \emph{citation ledger} verbatim; the model cites by opaque key; a script renders the numbered references from the ledger and refuses any key the ledger does not hold.
The model therefore never writes an author, a year, a venue or a DOI; an error in those fields can come only from a bibliographic record: the search record, or a CrossRef record that a correction or a venue fill brings in.
A second mechanism targets the failure the ledger cannot see: reader sub-agents record every quantitative claim of each paper, with its location, in a per-paper evidence file, and the procedure requires every number in the survey to trace to one of those files.

This report describes the skill, evaluates its first version on three survey benchmarks, and uses what the evaluation finds to improve it.
DAS-Bench~\citep{xu2026deep} carries the controlled comparison: 30 topics, the benchmark's own evaluator and judge plus a cross judge, three repetitions, and baselines that share the skill's search service, generator and judges, one of which receives exactly the papers the skill found; we also run the same agent without the skill.
SurveyLens~\citep{guo2026surveylens} adds 100 topics in ten disciplines and SurveyBench~\citep{sun2025surveybench} 20 more.
The main analyses after the first DAS-Bench comparison were written down before their outputs existed and are reported whatever they showed, although the first public version of this report left SurveyBench out (\cref{app:protocols}); we mark the exploratory ones.

The skill leads same-model baselines on DAS-Bench totals and on SurveyLens content under the cross judge and the discipline rubric, though SurveyBench's default judge scores its content lower; its outlines are flat, and a baseline told to write as much as the skill closes most of its DAS-Bench lead, with a study table in the skill's template accounting for most of the rest. Over the same agent without the skill, its DAS-Bench lead is \cEightDM{} under the main judge and \cEightDX{} under the cross judge.
Its references come from search records by construction. They carry fewer defective entries than those the same model writes from memory, by our verifier and after search agents audit the verifier's labels; against the agent without the skill the difference shows only after the audit. None of the skill's audited entries was invented, and a single call that writes its list from the same records does as well. Its surveys state many figures, and in a sample \cFourErrPctSkill\% of its numeric sentences get a cited figure wrong, nearly always by giving it the wrong meaning.
We then refine the skill offline: SkillRefiner~\citep{openhands2026skillrefiner} diagnoses \srTraces{} of its own evaluation traces, we apply its proposals by hand, and we test the result on \hoN{} topics whose traces stayed out of the refinement.
After that test we add a step that fills missing venues from CrossRef and test again on the same topics. \Cref{sec:submode} adds an opt-in submission-grade mode (v4) and checks it on three topics.

Our contributions are:
\begin{itemize}[leftmargin=1.5em,itemsep=2pt,topsep=2pt]
  \item \textbf{A citation-grounded survey procedure packaged as an agent skill} (\cref{sec:method}): facet-driven retrieval, a citation ledger that keeps the model out of the metadata path, evidence files that make numeric claims checkable, mechanical verification before delivery, and a venue fill that keeps the rule that corrections come from authoritative records.
  \item \textbf{An evaluation on three benchmarks, pre-registered after the first DAS-Bench comparison} (\cref{sec:setup,sec:results}): same-model baselines matched on retrieval, generator and judges, a length-matched control, the same agent without the skill, two judge models per benchmark (three judge configurations on SurveyLens), and a reference-integrity study in which search agents, blind to condition, audit the verifier's labels. With retrieval held fixed, the procedure adds \dNaivePoolM{} (95\% CI [\dNaivePoolLoM, \dNaivePoolHiM]) to the DAS-Bench total under that benchmark's main judge, \poolNoFigM{} ([\poolNoFigLoM, \poolNoFigHiM]) without the criterion that rewards its study table; with length also matched, \lmDiffM{} ([\lmLoM, \lmHiM]), and without that criterion nothing measurable (\lmNoFigM{}, [\lmNoFigLoM, \lmNoFigHiM]). Against the same agent without the skill, the lead is \cEightDM{} ([\cEightDLoM, \cEightDHiM]) under the main judge and \cEightDX{} ([\cEightDLoX, \cEightDHiX]) under the cross judge; what the skill adds is mostly in its references (\cref{sec:noskill}).
  \item \textbf{A refinement from the skill's own traces, applied by hand} (\cref{sec:refine}): failure labels taken from benchmark outcomes, what SkillRefiner diagnosed, why its merged output could not be used, the edits we made from its proposals, and a held-out test in which the refined skill's SurveyLens outline scores are no longer measurably below the baselines' and its content lead stays. Its main diagnoses were already visible in the scores, and no control separates what the traces added.
  \item \textbf{Findings about survey benchmarks} (\cref{sec:results,sec:discussion}): judges reward length, give headings added mechanically a quarter or less of the refined skill's outline gain, saturate on content and read a missing venue as poor formatting; with an arXiv-only evidence base, DAS-Bench's citation family is largely unassessable outside computer science; a judge re-scoring the same surveys agrees on the aggregate but barely on single topics.
\end{itemize}

\section{Related Work}
\label{sec:related}

\paragraph{Automatic survey generation.}
A line of systems decomposes survey writing into fixed stages run by dedicated components.
AutoSurvey retrieves papers and generates an outline, drafts subsections with specialized LLMs, then integrates and refines the result~\citep{wang2024autosurvey}.
SurveyForge derives outlines from the logical structure of human-written outlines and retrieved articles, and draws content from papers that a scholar-navigation agent retrieves from memory~\citep{yan2025surveyforge}.
SurveyX splits the process into preparation and generation phases, with online reference retrieval, an attribute-tree preprocessing step and a re-polishing pass~\citep{liang2025surveyx}.
InteractiveSurvey lets users refine intermediate components, such as reference categorization and the outline, during generation~\citep{wen2025interactivesurvey}.
LiRA assigns outlining, subsection writing, editing and reviewing to separate agents~\citep{go2026lira}.
STORM, which targets Wikipedia-like articles rather than surveys, models the pre-writing stage through perspective discovery and simulated question asking~\citep{shao2024assisting}.
DAS maintains explicit literature, organization, writing and finalization states over a metadata lake of arXiv papers (DAS-2M), and repairs only the writing states that a semantic review flags~\citep{xu2026deep}.
LitLLM retrieves papers by web search on keywords that an LLM extracts from the user's abstract and writes the review with retrieval-augmented prompting~\citep{agarwal2024litllm}; its follow-up splits the task into retrieval and writing, re-ranks the retrieved papers with attribution, and plans the review before writing it~\citep{agarwal2025litllms}.
Agentic AutoSurvey assigns paper search, topic clustering, writing and quality evaluation to four agents~\citep{liu2025agentic}, and SurveyGen adds quality indicators of the source papers to retrieval in a retrieval-augmented pipeline~\citep{bao2025surveygen}.
These systems encode the writing process in pipeline code.
\skill{} encodes it in a written procedure executed by a general agent, and puts its engineering effort into the path from a search result to a rendered reference.

\paragraph{Survey benchmarks.}
DAS-Bench pairs 30 topics with an evaluator of four criterion families judged by an LLM, including a citation family checked against an arXiv metadata lake~\citep{xu2026deep}.
SurveyLens collects 1{,}000 human-written surveys from ten disciplines, evaluates on 100 topics with ten per discipline, scores outline, content and references with generic and discipline-specific rubrics, and releases the outputs of nine systems on those topics~\citep{guo2026surveylens}.
SurveyBench draws its topics from recent arXiv papers and scores generated surveys against human-written ones~\citep{sun2025surveybench}.
All three rely on LLM judges.
Two other benchmarks lean on checks a judge does not make: ReportBench takes published arXiv surveys as references and checks a report's citations, and the faithfulness of cited statements, against their sources~\citep{li2025reportbench}; Bloom-Eval grades survey generators on six levels of Bloom's taxonomy and prefers deterministic algorithms to LLM judges~\citep{zhang2026bloom}.
We run the skill on all three, re-judge other systems' outputs where the benchmark releases them, and report where the judges' scores track properties other than survey quality, such as length.

\paragraph{Grounded scientific synthesis.}
Retrieval augmentation grounds generation in external documents~\citep{lewis2020retrieval}, and interleaving reasoning with tool calls lets an agent gather evidence while it works~\citep{yao2023react}.
For scientific literature, OpenScholar answers queries from passages of 45 million open-access papers and reports citation accuracy on par with human experts, against 78--90\% hallucinated citations for GPT-4o~\citep{asai2026synthesizing}.
PaperQA2 writes cited, Wikipedia-style summaries that its authors find more accurate than the human-written Wikipedia articles~\citep{skarlinski2024language}.
ALCE benchmarks citation quality in retrieval-augmented answers and finds that the best models lack complete citation support half of the time on ELI5~\citep{gao2023enabling}.
For literature reviews in particular, 55\% of the citations produced by ChatGPT-3.5 and 18\% of those by ChatGPT-4 were fabricated in one study of 42 topics, and a further 43\% and 24\% of the real citations carried substantive errors~\citep{walters2023fabrication}.
Recent measurements keep the problem current: thirteen LLMs hallucinate citations at rates from 14\% to 95\%~\citep{xu2026ghostcite}, and 3--13\% of the citation URLs that LLMs and deep research agents supply have no record in the Wayback Machine~\citep{rao2026detecting}.
Other systems also keep the model out of the citation path. OpenNovelty grounds its novelty reports in retrieved papers and cites them with evidence snippets~\citep{zhang2026opennovelty}, and an MCP server for DBLP lets a chatbot search the bibliography while the final entries are fetched from the database, bypassing the model~\citep{szeider2025unmediated}.
\skill{} applies the same principle across a long agent session: rather than asking the model to cite accurately, it makes a reference that did not come from search impossible to render, keeps every addition, drop and correction in an append-only ledger, and checks the delivered file against that ledger. The model stays responsible for what it says about each paper.

\paragraph{Improving agent procedures from traces.}
An agent skill is a document, so it can be revised like one.
SkillRefiner revises a deployed skill offline from historical execution traces and their outcomes: it summarizes successes and failures, clusters the summaries, proposes one edit per cluster, gates failure-derived edits on evidence, and merges the result into the skill~\citep{openhands2026skillrefiner}.
Other methods do the same for agent skills. Trace2Skill consolidates many execution trajectories into a skill directory~\citep{ni2026trace2skill}; EvoSkill proposes new skills or edits from failure analysis and keeps those that improve held-out validation~\citep{alzubi2026evoskill}; SkillOpt turns scored rollouts into bounded edits of a skill document, accepted only when a validation score improves~\citep{yang2026skillopt}; SkillRevise diagnoses defects from execution evidence and re-executes the candidates~\citep{liu2026skillrevise}.
We use SkillRefiner because it needs only the traces our evaluation had already produced, whereas EvoSkill, SkillOpt and SkillRevise score each candidate skill by running it.
We apply it to a skill whose outcomes come from survey benchmarks, with failure labels defined by same-model baselines, and test the refined skill on held-out topics.

\paragraph{LLM judges.}
Strong LLMs used as judges agree with human preferences at the level of inter-human agreement, but show position, verbosity and self-enhancement biases~\citep{zheng2023judging}.
Length bias in preference evaluation has been traced to the amount of information a longer response carries~\citep{hu2025explaining}.
Changing only the order of two responses can reverse a judge's verdict~\citep{wang2024large}.
A recent survey organizes the field by what to judge, how to judge and how to benchmark~\citep{li2025from}.
DAS-Eval uses a multimodal LLM judge and reports a cross-judge analysis~\citep{xu2026deep}.
We follow its main-judge configuration, add an independent cross judge, and report agreement at both the aggregate and the topic level.

\section{The \skill{} Skill}
\label{sec:method}

\begin{figure}[t]
  \centering
  \resizebox{\linewidth}{!}{
\begin{tikzpicture}[
  font=\sffamily\footnotesize,
  box/.style={draw=black!70, rounded corners=2pt, align=center, inner sep=3pt, minimum height=10mm, text width=24mm, fill=#1},
  box/.default=white,
  store/.style={draw=black!70, cylinder, shape border rotate=90, aspect=0.18, align=center, minimum height=12mm, minimum width=22mm, fill=#1, inner sep=2pt},
  store/.default=white,
  arr/.style={-{Stealth[length=2mm]}, thick, black!70},
  darr/.style={-{Stealth[length=2mm]}, thick, dashed, black!50},
  lab/.style={font=\sffamily\scriptsize, text=black!65, align=center, fill=white, inner sep=1pt},
  stage/.style={font=\sffamily\scriptsize\bfseries, text=black!60, rotate=90, anchor=south},
]
\node[box=blue!6]  (facets) at (0,0)    {\textbf{Facets}\\3--6 sub-questions};
\node[box=blue!6]  (quick)  at (3.6,0)  {\textbf{quick\_search}\\all facets, concurrent};
\node[box=blue!6]  (deep)   at (7.2,0)  {\textbf{deep\_search}\\backfill thin facets};
\node[store=orange!12] (ledger) at (10.8,0) {\textbf{Citation}\\\textbf{ledger}};
\draw[arr] (facets) -- (quick);
\draw[arr] (quick) -- node[lab, above=1pt]{coverage\\check}(deep);
\draw[arr] (deep) -- node[lab, above=1pt]{\texttt{add}}(ledger);
\draw[arr] (quick.north) to[out=25, in=155] node[lab, above]{\texttt{add}: records verbatim} (ledger.north);

\node[box=green!7]  (fetch)    at (3.6,-2.1) {\textbf{Reading mode}\\full text (WisDoc)\\else abstract};
\node[box=green!7]  (readers)  at (7.2,-2.1) {\textbf{Reader sub-agents}\\$\approx$3 papers each};
\node[store=green!12] (evidence) at (10.8,-2.1) {\textbf{Evidence}\\\texttt{<key>.md}};
\draw[arr] (ledger.south) -- ++(0,-0.45) -| node[lab, pos=0.3]{select / \texttt{drop}}(fetch.north);
\draw[arr] (fetch) -- (readers);
\draw[arr] (readers) -- node[lab, above=1pt]{quoted\\numbers}(evidence);

\node[box=purple!6] (draft)  at (0,-4.2)    {\textbf{Draft}\\cites keys only\\\texttt{[wp:a3f21c]}};
\node[box=purple!6] (render) at (3.6,-4.2)  {\textbf{render}\\keys $\rightarrow$ \texttt{[n]}\\+ reference list};
\node[box=red!7]    (check)  at (7.2,-4.2)  {\textbf{check}\\+ DOI resolver};
\node[box=black!5]  (out)    at (10.8,-4.2) {\textbf{literature.md}\\(delivered)};
\draw[arr] (draft) -- (render);
\draw[arr] (render) -- (check);
\draw[arr] (check) -- node[lab, above=1pt]{pass}(out);
\draw[darr] (evidence.south) -- (10.8,-3.15) -- node[lab, pos=0.5, above]{synthesis from evidence}(0,-3.15) -- (draft.north);
\draw[darr] ([xshift=8mm]evidence.south) -- (11.6,-3.45) -- node[lab, pos=0.5, below]{numbers must match}(8.0,-3.45) -- ([xshift=8mm]check.north);
\draw[darr] (ledger.east) -- (12.45,0) -- (12.45,-5.15) -- node[lab, pos=0.5, below]{metadata enters the survey only through \texttt{render}}(3.6,-5.15) -- (render.south);

\node[stage] at (-1.75,0)    {Retrieve};
\node[stage] at (-1.75,-2.1) {Read};
\node[stage] at (-1.75,-4.2) {Write \& verify};
\end{tikzpicture}}
  \caption{\textbf{Overview of \skill{}.}
    The agent decomposes a topic into facets and searches each one.
    Every search hit enters an append-only citation ledger.
    Reader sub-agents turn full texts, or abstracts when no full text is available, into per-paper evidence files.
    The agent writes a draft that cites ledger keys only; a script renders the numbered citations and the reference list from the ledger, and a checker verifies that every citation traces to a search result.}
  \label{fig:overview}
\end{figure}
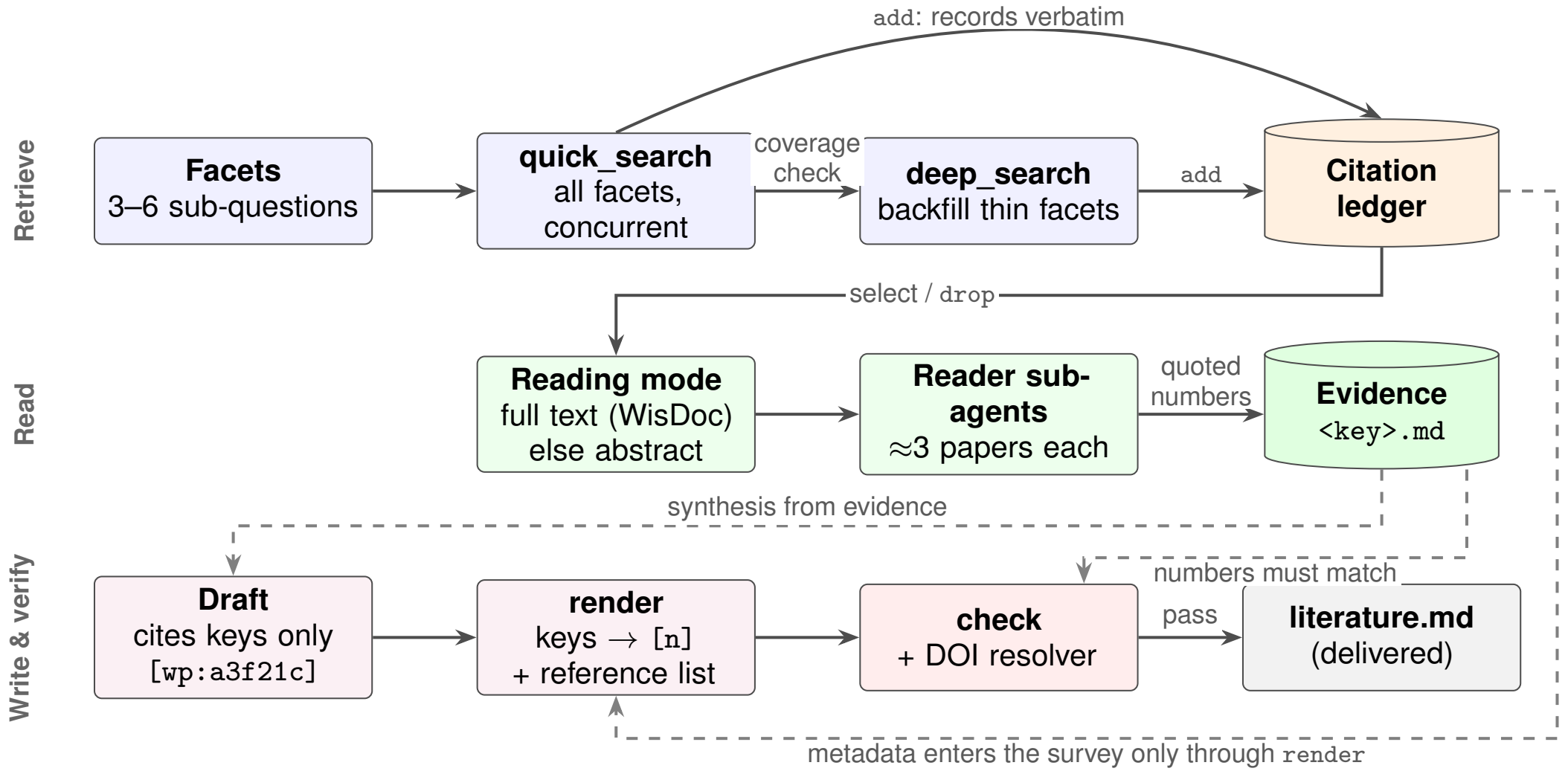

\skill{} is an \emph{agent skill}: a natural-language operating procedure (\texttt{SKILL.md}) plus a small set of scripts, loaded on demand by a coding agent that supports the Agent Skills format~\citep{anthropic2026agent}.
The skill adds no model weights and no fixed pipeline code.
The host agent reads the procedure, calls the scripts through its shell tool, and delegates reading to parallel sub-agents.
In this report the host is Claude Code~\citep{anthropic2026claude}, run headless, with the underlying language model swapped through an Anthropic-compatible gateway (\cref{sec:setup}).
\Cref{fig:overview} summarizes the workflow; the rest of this section describes its parts.

\subsection{Design principle: the model is not in the citation path}
\label{sec:principle}

Earlier versions of the skill asked the model to copy citation metadata faithfully from search results.
That failed for a structural reason.
By the time the model writes the reference list, the search results are several tool calls, several sub-agents and often one context compaction in the past.
``Copy faithfully'' becomes ``recall faithfully'', and recalled bibliographic detail is where wrong authors, shifted years and wrong page numbers come from~\citep{walters2023fabrication}.
The skill therefore removes the model from the path between a search result and the rendered reference list:
\begin{center}
  \texttt{search result} $\xrightarrow{\texttt{add}}$ \texttt{ledger} $\xrightarrow{\texttt{render}}$ \texttt{reference list}
\end{center}
The model cites by opaque key (\texttt{[wp:a3f21c]}).
It never types an author, year, venue or DOI.
Every other component of the skill serves one of two goals: widen what enters the ledger (\cref{sec:search}), or make what the prose says about each cited paper checkable (\cref{sec:reading}).

\subsection{Facet decomposition and retrieval}
\label{sec:search}

Before searching, the agent names three to six sub-questions that organize the topic, for example the efficiency--safety trade-off in a delivery-method topic, rather than generic buckets such as ``foundational'' and ``recent''.
Each facet becomes a natural-language query to the WisPaper scholarly search service, reached through the Model Context Protocol (MCP).
The service offers two tools.
\texttt{quick\_search} returns up to a requested number of papers, ranked by relevance, in a few seconds.
\texttt{deep\_search} runs a multi-step search with per-paper relevance verification; it takes 40--220\,s depending on the number of papers requested and considers two to four times as many candidates.
In our measurements the two tools return largely disjoint paper sets for the same query.
The skill therefore runs one concurrent \texttt{quick\_search} round over all facets, checks coverage, and runs one \texttt{deep\_search} backfill round aimed only at thin or off-target facets.
The procedure instructs the agent to judge a facet's coverage by reading titles, not by counting hits, since the backend rarely returns an empty list even for a nonsensical query.

\subsection{The citation ledger}
\label{sec:ledger}

The ledger (\texttt{citations.jsonl}) is an append-only event log.
Each search result that the agent ingests becomes an \texttt{add} event holding the record verbatim.
Records are keyed by a hash of the most durable identity available: DOI before arXiv identifier before normalized title.
Two records collapse into one entry when they share any identity, so a paper surfacing in three facets with different capitalization gives one reference, not three.
The ledger supports four further operations:
\begin{itemize}[leftmargin=1.5em,itemsep=1pt,topsep=2pt]
  \item \texttt{drop} removes a paper from the active set with a recorded reason; the event stays in the log, so a later round does not silently re-add it.
  \item \texttt{revise -{}-from crossref} replaces a scraped field with the authoritative CrossRef record and keeps the old value in the log. A correction must come from a citable source, never from the model's memory.
  \item \texttt{render} compiles \texttt{literature.draft.md} into \texttt{literature.md}: it replaces keys with numbers in order of first appearance and appends a reference list built from the ledger. It refuses, naming the key, if a draft cites a key the ledger does not hold.
  \item \texttt{check} re-renders the draft and diffs the result against the delivered file. A mismatch means the delivered file was edited after rendering, which is indistinguishable from a citation smuggled in from memory; the procedure forbids delivery until it is fixed. All 120 DAS-Bench sessions we re-checked delivered a file that passes this test (\cref{sec:process}).
\end{itemize}
Numbering is derived, never maintained. \Cref{app:examples} shows a ledger record, an evidence file and rendered entries from the v1 and v3 surveys of one topic.
The agent can insert, reorder and cut papers while drafting without renumbering anything.

\subsection{Reading into evidence}
\label{sec:reading}

The ledger guarantees that \texttt{[3]} is a paper the search service returned, cited with the metadata of that record.
It cannot guarantee that \texttt{[3]} reported the number the prose attributes to it.
The skill addresses this second failure with per-paper evidence files.

\paragraph{Reading mode.}
The skill first fixes a reading mode: abstracts only, full text required, or full text when available with abstract fallback.
In an interactive session the agent asks the user; in a non-interactive run it takes the third mode.
Full texts are obtained by passing the paper's PDF URL to the WisDoc document-parsing service, which returns Markdown.
Papers whose PDF cannot be fetched (publisher 403, landing pages, parse timeouts) fall back to their search-result abstract.

\paragraph{Evidence files.}
Reader sub-agents, each given a small batch of papers (the procedure suggests about three; \cref{tab:process} shows the counts in practice), write one file per paper, \texttt{evidence/<key>.md}.
Each file states its source (full text or abstract) on its first line and records three things: the compact facts for a study table, every quantitative claim quoted with its location in the paper, and the paper's position among the others, including the limitations its authors admit.
Readers working from an abstract must write ``not stated in the abstract'' for anything the abstract omits.
The writing rule that follows is simple: every specific number in the survey must trace to a line in some evidence file. \texttt{check} applies a stricter test: it looks for each figure in the evidence files of the papers its sentence cites (\cref{sec:verify}).

\subsection{Synthesis-oriented writing}
\label{sec:writing}

After reading, the agent refines the facets into three to six themes that become section headings.
The procedure forbids the \emph{study-by-study field dump}, in which each paper receives its own block of method and result bullets.
Each paragraph must make a point about the field and cite the several papers that support or complicate it.
Per-paper facts appear once, in an ``At a glance'' study table whose last column records read depth.
The survey ends with a critical assessment of the evidence and a list of concrete gaps.

\subsection{Verification before delivery}
\label{sec:verify}

The final step runs \texttt{check} and a DOI resolver.
\texttt{check} fails on any key absent from the ledger and on any difference between the delivered file and a fresh render.
It also emits warnings that need the agent's judgment: a figure in the prose that does not occur in the cited paper's evidence file (a figure is a decimal, a percentage or an integer of at least 10 that is not a year or part of a name such as GPT-4; it matches when the same digits occur as a number in the file, thousands separators removed), a cited paper without an evidence file, and scrape damage that the ledger preserved faithfully, such as a missing author list or a conference name attached to an arXiv DOI.
The DOI resolver queries \texttt{doi.org} for every DOI and prints the CrossRef title beside it, which catches a DOI that was mis-scraped at the source.

\subsection{What the refined version changes}
\label{sec:v3}

This section describes the first version (v1), which \cref{sec:results} evaluates.
The refined version (v3, \cref{sec:refine}) keeps every mechanism above. Three of its changes matter most; \cref{app:refine-edits} lists all eight.
Before writing, the agent locks a hierarchical outline in a file: each theme splits into two to four subsections, and under each subsection the outline lists the claims to be made with the ledger keys that support them and the depth at which each paper was read.
In the new survey template, the introduction comes first and opens with the bottom line; each theme has subsections and a comparison table; and the per-paper study table moves to an appendix.
Before rendering, a \texttt{fill} step looks up every cited entry that lacks a venue in CrossRef and fills the empty fields from the matching record, logged as a revision with its source.
A separate, opt-in submission-grade mode (v4, \cref{sec:submode}; v4 is v3 with this mode added, and \cref{sec:results,sec:refine} evaluate v1 to v3 only) adds scope criteria, logged search rounds, figures drawn from the ledger and the outline, and a handoff list for the author.

\subsection{What the skill does not do}
\label{sec:nondesign}

The skill delivers a Markdown document.
Outside the submission-grade mode it draws no figures beyond tables; in no mode does it apply page layout or produce \LaTeX.
It performs no claim-level verification beyond the number-matching warning in \texttt{check}.
We keep these boundaries in mind when interpreting the manuscript-level scores in \cref{sec:results}.

\section{Experimental Setup}
\label{sec:setup}

\subsection{Benchmarks and metrics}
\label{sec:bench}

We use three benchmarks with different scopes and judges.
DAS-Bench carries the main controlled comparison (\cref{sec:results}); SurveyLens adds breadth across disciplines; SurveyBench, the smallest, is reported in \cref{app:surveybench}.

\paragraph{DAS-Bench.}
DAS-Bench~\citep{xu2026deep} contains 30 survey topics: 21 computer-science topics (identifiers 001--021) and nine topics from biology, medicine, materials science, meteorology, remote sensing, finance and uncertainty estimation (022--030).
Its evaluator, DAS-Eval, scores a survey on four families of four criteria each, every criterion an integer from 1 to 5:
\begin{itemize}[leftmargin=1.5em,itemsep=1pt,topsep=2pt]
  \item \textbf{\BSC{}} (balanced scholarly citation): claim-level citation support, reference faithfulness, multi-reference synthesis, and citation distribution balance. The judge sees sampled claim contexts together with an \emph{evidence card} for each cited paper, built from the DAS-2M metadata record of its arXiv identifier.
  \item \textbf{\TSQ{}} (taxonomic synthesis): research-space coverage, taxonomy clarity, organization, and synthesis insight with gap analysis.
  \item \textbf{\HDQ{}} (hierarchical drafting): multi-level goal alignment, paragraph argument progression, claim specificity, and local synthesis instead of enumeration.
  \item \textbf{\MAR{}} (manuscript artifact reliability): citation and reference presentation, figure and table quality, layout, and component completeness, judged from rendered page images.
\end{itemize}
A family score is the mean of its four criteria; the total is the mean of all 16.
Following the protocol, scores are first averaged over topics at the criterion level.

\paragraph{Deviation from the protocol.}
DAS-Bench defines each instance as a topic plus a frozen pool of 300 candidate papers, but the public release contains only the topic list~\citep{xu2026deep}.
All systems in this report therefore retrieve their own literature.
The protocol requires this choice to be reported; it also means that our absolute scores are not directly comparable with the published leaderboard, which we quote only as a reference scale.

\paragraph{SurveyLens.}
SurveyLens~\citep{guo2026surveylens} pairs 100 topics, ten from each of ten disciplines (biology, business, computer science, education, engineering, environmental science, medicine, physics, psychology, sociology), with a human-written survey for each, and releases the outputs of nine systems on the same topics.
Its evaluator scores three components of a survey from 1 to 5: the outline, which the judge sees as the list of section headings only; the content; and the reference list.
We use the benchmark's generic rubric with its configured judge as the primary measure, and its discipline-specific rubric, with criteria regenerated by the released scripts, as a secondary one; we did not run its embedding-based alignment metric.
The human survey of each topic is withheld from every system we run: a filter removes it from search results, a hook blocks fetching it, and a post-hoc audit of every session found no citation of it (\cref{app:surveylens}).
We re-judge the nine systems' outputs with our judges so that all scores are comparable.

\paragraph{SurveyBench.}
SurveyBench~\citep{sun2025surveybench}, absent from the first version of this report for the reason given in \cref{app:surveybench}, poses 20 computer-science topics and scores content (five criteria) and outline (three criteria) against a human-written reference survey, which we withhold in the same way.

\subsection{Conditions}
\label{sec:conditions}

\Cref{tab:conditions} lists the systems.
All generation uses \dsflash{}~\citep{deepseekai2026deepseekv41} through the same gateway unless stated otherwise.

\begin{table}[t]
  \centering
  \caption{\textbf{Evaluated conditions.} In condition names, ``Pool'' means the set of candidate papers the generator may cite. Runs $r_1$--$r_3$ are independent repetitions with identical inputs.}
  \label{tab:conditions}
  \small
  \begin{tabular}{@{}llp{5.2cm}c@{}}
    \toprule
    Condition & Generator & Retrieval, reading and writing & Runs \\
    \midrule
    \textsc{Skill-Full} & \dsflash{} & \skill{}, reading mode ``full text when available, else abstract'' & $r_1$--$r_3$ \\
    \textsc{Skill-Abs} & \dsflash{} & \skill{}, reading mode ``abstracts only'' & $r_1$ \\
    \textsc{NoSkill-Agent} & \dsflash{} & the \textsc{Skill-Full} agent session without the skill and its scripts, the document parser among them, with the search service as tools; writes its own reference list & $r_1$ \\
    \textsc{NaiveRAG-Own} & \dsflash{} & one \texttt{quick\_search} with the topic as query; one generation call over the returned abstracts & $r_1$ \\
    \textsc{NaiveRAG-Pool} & \dsflash{} & the active ledger of \textsc{Skill-Full} $r_1$ as the pool; one generation call over its abstracts & $r_1$ \\
    \textsc{NaiveRAG-Pool-Long} & \dsflash{} & as \textsc{NaiveRAG-Pool}, asked for as many words as \textsc{Skill-Full} wrote on the topic; an outline call, then one call per section & $r_1$ \\
    \textsc{NoRAG} & \dsflash{} & no papers; one call that writes the survey and its own reference list from memory & $r_1$ \\
    \textsc{Pool-Free} & \dsflash{} & as \textsc{NaiveRAG-Pool}, but the model writes its own reference list & $r_1$ \\
    \textsc{Skill-Full} (pilot) & \opus{} & as \textsc{Skill-Full}; topics 003 and 027 only & $r_1$ \\
    \bottomrule
  \end{tabular}
\end{table}

The two naive baselines isolate different parts of the skill.
\textsc{NaiveRAG-Own} uses the same search backend but none of the skill's procedure, and measures the skill end to end.
\textsc{NaiveRAG-Pool} receives exactly the papers that \textsc{Skill-Full} $r_1$ found, so the comparison holds retrieval fixed and measures what the agentic reading and writing add.
Both baselines cite by list index; a script renumbers the citations and builds the reference list from the retrieval records, so neither baseline can invent a reference either.
\textsc{Skill-Abs} changes only the reading-mode line of the prompt and measures the contribution of full-text reading.
\textsc{NoSkill-Agent} runs the same agent session with the same generator and search service but without the skill, whose scripts include the document parser, and so measures what the skill as a whole adds to the agent; we added it after an internal review, with its comparison and decision rule written down first (\cref{sec:noskill}).
\textsc{NaiveRAG-Pool-Long} controls for length (\cref{sec:lengthmatched}). \textsc{NoRAG}, \textsc{Pool-Free} and \textsc{NoSkill-Agent} are the conditions whose model writes reference metadata itself, and serve the reference-integrity study (\cref{sec:integrity,sec:noskill}).
On SurveyLens and SurveyBench we run \textsc{Skill-Full}, \textsc{NaiveRAG-Own} and \textsc{NaiveRAG-Pool} once per topic.

\paragraph{Skill versions.}
\Cref{sec:results} evaluates the first version of the skill (v1).
\Cref{sec:refine} refines it from its own traces into v2 and v3 and tests them on held-out topics; \cref{sec:submode} adds a submission-grade mode (v4).
All versions share the ledger, the evidence files and the checks of \cref{sec:method}.

\subsection{Execution}
\label{sec:exec}

Each skill run is one headless Claude Code~\citep{anthropic2026claude} session (version 2.1.284) with a fixed prompt (\cref{app:prompts}).
The prompt names the topic, fixes the reading mode, asks for a comprehensive English survey, and states that the run is non-interactive.
It does not mention the evaluation criteria.
Each session has a three-hour limit; four ($r_1$) to six (later runs) sessions run concurrently.

\paragraph{Isolation.}
The agent executes shell commands without per-command approval.
We therefore run every session in a container as an unprivileged user whose environment holds only three items: the gateway token, the search-service token, and the document-parsing endpoint.
All reported runs use this setup. It isolates the sessions from our own environment, not from each other: concurrent sessions ran as the same user (\cref{app:incidents}).

\subsection{From survey to evaluator input}
\label{sec:convert}

DAS-Eval consumes a PDF and a map from citation numbers to arXiv identifiers.
We render \texttt{literature.md} to PDF with Pandoc and XeLaTeX using the default template, without styling, because \MAR{} is meant to judge the artifact the system delivers.
For the citation map we re-derive the numbering with the skill's own ledger code, then take the arXiv identifier from the ledger record (arXiv field, arXiv DOI, or arxiv.org URL).
When a record has none, we look up its normalized title in DAS-2M (1,471,092 records) and accept only a unique exact match; a variant with an ``Acronym:'' prefix removed must be at least 20 characters long.
Spot checks of 50 mapped citations found no mismatch.
The survey text is never modified.

\subsection{Evaluation}
\label{sec:eval}

We run the released DAS-Eval code without modification, passing paths and configuration only through its command-line options.
Preprocessing uses MinerU~\citep{wang2024mineru} 2.7.6 with PDF-Extract-Kit-1.0 at the commit pinned by the evaluator, and renders pages at 160\,dpi.

\paragraph{Judges.}
The \emph{main judge} is \mainjudge{}\footnote{Qwen3.5 has no technical report; we cite it as its model card recommends.}~\citep{qwen2026qwen35}, the model used by DAS-Bench, with the paper's settings: temperature 0.2, reasoning disabled and 4{,}096 output tokens.
We call it through a commercial gateway, so its serving precision may differ from the FP8 deployment in the original work.
The \emph{cross judge} is \xjudge{} with the settings the original work used for its cross-judge analysis: temperature 0.6, a 1{,}800\,s timeout and up to eight retries of a failed request.
The original cross judge, Kimi K2.6, is not available through our gateway.
A judge output that cannot be parsed into scores is never converted into a score; the request is repeated with identical settings. The original work allows three attempts and resumption of failed requests; we allow up to six attempts per metric family, for every condition alike, and report how many were needed (\cref{app:retries}).

On SurveyLens the benchmark judge is the benchmark's configured model, \slbenchjudge{} (served as its instruction-tuned 2507 release, the version our gateway offers), with two passes; the cross judge is \slcrossjudge{}, the DAS-Bench main judge, with one pass.
On SurveyBench we use the benchmark's default judge, \texttt{gpt-4o-mini} (three passes), and \slcrossjudge{} (two passes).
A judge call whose output falls outside the score range is repeated.
In what follows, ``main'' and ``cross judge'' on DAS-Bench mean \mainjudge{} and \xjudge{}; on SurveyLens and SurveyBench, ``benchmark judge'' means the benchmark's configured model and ``cross judge'' means \slcrossjudge{}. SurveyLens's two rubrics under the benchmark judge and its cross judge make three judge configurations from two models.

\paragraph{Pre-registration.}
The main analyses after the DAS-Bench comparison (the length-matched baseline, SurveyLens, SurveyBench, the reference-integrity study, the refinement labels and the held-out tests) were written down before their outputs existed: conditions, metrics, comparison and, where there is one, the rule that decides how a result is read.
Changes made afterwards are logged with a time stamp and a reason, and a result is reported whatever it shows. We broke that commitment once: the first public version of this report left SurveyBench out after we had seen its result. Analyses outside a protocol are marked exploratory; the submission-grade checks of \cref{sec:submode} had no protocol.
\Cref{app:protocols} gives each protocol's decision rule and every deviation, including two errors in our own reference verifier that we found after seeing its first results.

\paragraph{Cost.}
Generation cost uses the gateway's list prices and the token counts reported by each session.

\section{Results for the First Version}
\label{sec:results}

\begin{table}[t]
  \centering
  \caption{\textbf{Main results on DAS-Bench (30 topics).} Family scores on a 1--5 scale under the main judge (\mainjudge{}) and the cross judge (\xjudge{}). \textsc{Skill-Full} is the mean over runs $r_1$--$r_3$ on the topics scored in every run, with the standard deviation of the three run means on the total as subscript (family-level standard deviations are at most 0.09). \textsc{NoSkill-Agent} is the same agent session without the skill (\cref{sec:noskill}). Leaderboard rows use the original judge deployment and the frozen candidate pools; they are shown for scale only and are not comparable (\cref{sec:bench}). The leaderboard's Naive RAG is the original authors' system, not our \textsc{NaiveRAG} baselines.}
  \label{tab:main}
  \footnotesize
  \setlength{\tabcolsep}{2.4pt}
  \begin{tabular}{@{}l ccccc ccccc@{}}
    \toprule
    & \multicolumn{5}{c}{Main judge} & \multicolumn{5}{c}{Cross judge} \\
    \cmidrule(lr){2-6}\cmidrule(l){7-11}
    Condition & \BSC{} & \TSQ{} & \HDQ{} & \MAR{} & Total & \BSC{} & \TSQ{} & \HDQ{} & \MAR{} & Total \\
    \midrule
    \textsc{Skill-Full} & 3.75 & 4.71 & 4.77 & 4.31 & \textbf{4.38$_{\pm0.03}$} & 3.64 & 4.83 & 4.97 & 3.85 & 4.32$_{\pm0.03}$ \\
    \textsc{Skill-Abs} & 3.83 & 4.51 & 4.47 & 4.30 & 4.28 & 3.82 & 4.83 & 4.85 & 4.02 & \textbf{4.38} \\
    \textsc{NoSkill-Agent} & 3.75 & 4.90 & 4.80 & 4.03 & 4.37 & 3.66 & 4.78 & 4.78 & 3.78 & 4.25 \\
    \textsc{NaiveRAG-Pool} & 3.65 & 4.17 & 3.88 & 4.00 & 3.92 & 3.54 & 4.36 & 4.17 & 3.59 & 3.92 \\
    \textsc{NaiveRAG-Own} & 3.40 & 3.59 & 3.47 & 4.05 & 3.63 & 3.36 & 3.62 & 3.58 & 3.69 & 3.56 \\
    \midrule
    \multicolumn{11}{@{}l}{\emph{DAS-Bench leaderboard (reference scale only)}} \\
    DAS & 3.85 & 4.22 & 4.28 & 5.00 & 4.34 & \multicolumn{5}{c}{---} \\
    Human & 3.84 & 4.29 & 4.24 & 5.00 & 4.34 & \multicolumn{5}{c}{---} \\
    Naive RAG & 3.73 & 4.06 & 4.22 & 4.09 & 4.03 & \multicolumn{5}{c}{---} \\
    \bottomrule
  \end{tabular}
\end{table}

\begin{table}[t]
  \centering
  \caption{\textbf{Paired differences over topics.} $\Delta$ is the mean difference in total score between \textsc{Skill-Full} (averaged over its runs) and the other condition on the same topic, with a 95\% bootstrap confidence interval (10{,}000 resamples of topics) and the number of topics on which \textsc{Skill-Full} scores higher. Family columns give the mean difference per family.}
  \label{tab:paired}
  \small
  \setlength{\tabcolsep}{3.5pt}
  \begin{tabular}{@{}l l c c c cccc@{}}
    \toprule
    \textsc{Skill-Full} & Judge & $\Delta$ Total & 95\% CI & Wins & \BSC{} & \TSQ{} & \HDQ{} & \MAR{} \\
    \midrule
    \multirow{2}{*}{$-$ \textsc{NaiveRAG-Own}} & main & +0.76 & [+0.64, +0.86] & 29/30 & +0.35 & +1.12 & +1.31 & +0.26 \\
     & cross & +0.76 & [+0.66, +0.86] & 30/30 & +0.28 & +1.21 & +1.40 & +0.16 \\ \addlinespace
    \multirow{2}{*}{$-$ \textsc{NaiveRAG-Pool}} & main & +0.46 & [+0.36, +0.56] & 30/30 & +0.10 & +0.54 & +0.90 & +0.31 \\
     & cross & +0.41 & [+0.30, +0.51] & 28/30 & +0.10 & +0.47 & +0.80 & +0.26 \\ \addlinespace
    \multirow{2}{*}{$-$ \textsc{Skill-Abs}} & main & +0.11 & [+0.00, +0.23] & 17/30 & \ensuremath{-}0.08 & +0.20 & +0.31 & +0.01 \\
     & cross & \ensuremath{-}0.06 & [\ensuremath{-}0.12, +0.01] & 10/30 & \ensuremath{-}0.18 & +0.01 & +0.12 & \ensuremath{-}0.17 \\ \addlinespace
    \multirow{2}{*}{$-$ \textsc{NoSkill-Agent}} & main & +0.01 & [\ensuremath{-}0.07, +0.10] & 13/30 & +0.00 & \ensuremath{-}0.19 & \ensuremath{-}0.03 & +0.28 \\
     & cross & +0.07 & [+0.01, +0.15] & 15/30 & \ensuremath{-}0.02 & +0.05 & +0.20 & +0.06 \\ \addlinespace
    \bottomrule
  \end{tabular}
\end{table}

\subsection{Against same-model baselines on DAS-Bench}
\label{sec:main}

\begin{figure}[t]
  \centering
  \includegraphics[width=\linewidth]{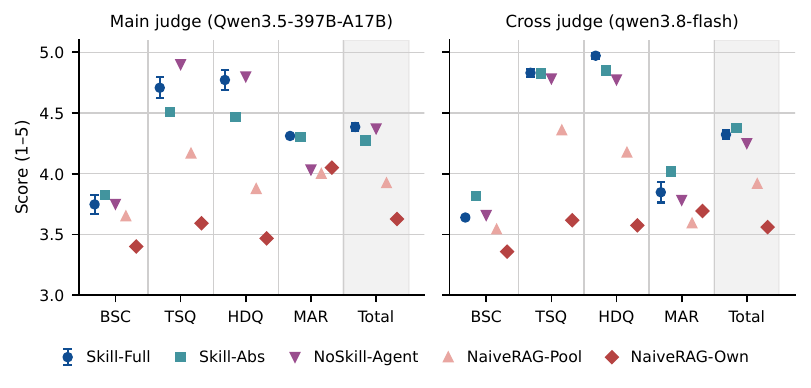}
  \caption{\textbf{Both skill conditions lead the single-call baselines on organization (\TSQ{}) and drafting (\HDQ{}) under both judges; on \BSC{} and \MAR{} the gaps are smaller.} The same agent without the skill sits close to \textsc{Skill-Full}: above it on \TSQ{} under the main judge, below it on \HDQ{} under the cross judge (\cref{tab:paired}). Points are means over topics; error bars on \textsc{Skill-Full} give the standard deviation of the three run means. The shaded column is the total, the mean of all 16 criteria. The vertical axis starts at 3.0. \Cref{tab:main} gives the values.}
  \label{fig:families}
\end{figure}

\Cref{tab:main} reports family scores for all conditions and \cref{fig:families} shows them side by side.
\textsc{Skill-Full} reaches a total of \SkillFullTotalM{} under the main judge and \SkillFullTotalX{} under the cross judge.
Across its three runs the condition means have a standard deviation of \SkillFullTotalSdM{} and \SkillFullTotalSdX{}, an order of magnitude less than the gaps to the baselines.

\begin{figure}[t]
  \centering
  \includegraphics[width=\linewidth]{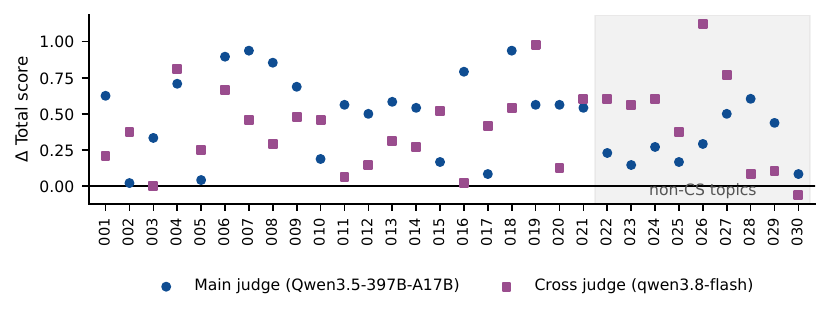}
  \caption{\textbf{\textsc{Skill-Full} scores above \textsc{NaiveRAG-Pool} on \dNaivePoolWinsM{} of 30 topics under the main judge and \dNaivePoolWinsX{} under the cross judge.} Points are per-topic differences in total score; both conditions draw on the same candidate papers. The shaded region marks the nine non-computer-science topics.}
  \label{fig:paired}
\end{figure}

\Cref{tab:paired} compares conditions topic by topic.
Against \textsc{NaiveRAG-Own}, which uses the same search service, generator and judges but none of the procedure, \textsc{Skill-Full} is ahead by \dNaiveOwnM{} (95\% CI [\dNaiveOwnLoM, \dNaiveOwnHiM]) under the main judge and by \dNaiveOwnX{} under the cross judge, and wins on \dNaiveOwnWinsM{} of \dNaiveOwnNM{} and \dNaiveOwnWinsX{} of \dNaiveOwnNX{} topics.
The more informative comparison is with \textsc{NaiveRAG-Pool}, which receives exactly the candidate pool the skill found in $r_1$.
With retrieval held fixed, \textsc{Skill-Full} is still ahead by \dNaivePoolM{} (95\% CI [\dNaivePoolLoM, \dNaivePoolHiM]) and \dNaivePoolX{} (95\% CI [\dNaivePoolLoX, \dNaivePoolHiX]), and wins on \dNaivePoolWinsM{} of \dNaivePoolNM{} and \dNaivePoolWinsX{} of \dNaivePoolNX{} topics (\cref{fig:paired}).
These counts compare the mean of three runs with a single baseline run; compared run by run, \textsc{Skill-Full} still scores higher in \dNaivePoolRunWinsM{} of \dNaivePoolRunPairsM{} pairs under the main judge and \dNaivePoolRunWinsX{} of \dNaivePoolRunPairsX{} under the cross judge.
Most of this gap is organization and drafting: the \HDQ{} difference is \dNaivePoolHDQM{} and the \TSQ{} difference \dNaivePoolTSQM{} under the main judge, against \dNaivePoolBSCM{} for \BSC{}.
Given the same papers, a single generation call cites almost all of them (on average \refsNaivePool{} references in \wordsNaivePool{} words, against \refsSkillFull{} references in \wordsSkillFull{} words for the skill) and receives lower drafting scores; the judges' rationales point to sections that list papers one after another, for example ``passages often read as annotated bibliographies, introducing one paper after another'' (topic 013, main judge).
The judges' rationales credit the skill with writing by theme. Both baselines are single generation calls; \cref{sec:noskill} compares the skill with the same agent working without it.
The skill also writes about twice as much, and \cref{sec:lengthmatched} tests how much of the gap that explains.

\begin{table}[t]
  \centering
  \caption{\textbf{Length-matched baseline on DAS-Bench} (30 topics). \textsc{NaiveRAG-Pool-Long} receives the same
  candidate papers as \textsc{NaiveRAG-Pool} and is asked to write as many words as \textsc{Skill-Full} wrote on that
  topic. Differences are \textsc{Skill-Full} (mean of three runs) minus the baseline, with paired 95\% bootstrap CIs.}
  \label{tab:lm}
  \small
  \begin{tabular}{@{}lcc@{}}
    \toprule
    & main judge & cross judge \\
    \midrule
    \textsc{NaiveRAG-Pool-Long} total & \lmTotalM{} & \lmTotalX{} \\
    \textsc{Skill-Full} $-$ \textsc{Pool-Long} & \lmDiffM{} [\lmLoM, \lmHiM] & \lmDiffX{} [\lmLoX, \lmHiX] \\
    \quad topics won & \lmWinsM{}/\lmNM{} & \lmWinsX{}/\lmNX{} \\
    \quad \BSC{} / \TSQ{} / \HDQ{} / \MAR{} & \lmBscM{} / \lmTsqM{} / \lmHdqM{} / \lmMarM{} & \lmBscX{} / \lmTsqX{} / \lmHdqX{} / \lmMarX{} \\
    \textsc{Pool} gap closed by \textsc{Pool-Long} & \lmCloseM\% & \lmCloseX\% \\
    \midrule
    \multicolumn{3}{@{}l}{\textit{Exploratory, after an internal review:} \textsc{Skill-Full} $-$ \textsc{Pool-Long} on the total}\\
    \quad without figure/table quality & \lmNoFigM{} [\lmNoFigLoM, \lmNoFigHiM] & \lmNoFigX{} [\lmNoFigLoX, \lmNoFigHiX] \\
    \quad without it and reference presentation & \lmNoFigRefM{} [\lmNoFigRefLoM, \lmNoFigRefHiM] & \lmNoFigRefX{} [\lmNoFigRefLoX, \lmNoFigRefHiX] \\
    \bottomrule
  \end{tabular}
\end{table}

\subsection{A baseline that writes as much}
\label{sec:lengthmatched}

\textsc{Skill-Full} surveys are about twice as long as the baselines' (median body \lmWordsSkill{} words against \lmWordsPool{} for \textsc{NaiveRAG-Pool}), and within each baseline the longer surveys score higher on \TSQ{} and \HDQ{} under the cross judge ($r$ from \lenRMin{} to \lenRMax{}); under the main judge the relation holds for \textsc{NaiveRAG-Own} (\lenRMainOwnMin--\lenRMainOwnMax) but not for \textsc{NaiveRAG-Pool} (\lenRMainPoolMin{} to \lenRMainPoolMax).
The comparison above therefore cannot separate writing better from writing more.
\textsc{NaiveRAG-Pool-Long} receives the same candidate papers as \textsc{NaiveRAG-Pool} and is told to write as many words as the skill wrote on that topic.
In a pilot, a single call fell short of the target, so the baseline writes an outline with a word budget per section and then each section in its own call, as its protocol fixed in advance for that case.
Its surveys reach \lmRatioMin--\lmRatioMax{} of the target (median \lmRatioMed{}, \lmWordsPoolLong{} words).

The skill still leads (\cref{tab:lm}): by \lmDiffM{} (95\% CI [\lmLoM, \lmHiM]) under the main judge and by \lmDiffX{} ([\lmLoX, \lmHiX]) under the cross judge, so the pre-registered rule for this comparison, a CI lower bound above 0 under both judges, is met.
The lead is a third of what it was.
A baseline that writes as much, section by section, closes \lmCloseM\% of the gap to \textsc{NaiveRAG-Pool} under the main judge and \lmCloseX\% under the cross judge, and the main judge prefers the skill on only \lmWinsM{} of \lmNM{} topics.
What remains sits in one criterion: the skill puts a study table in every survey and scores \lmFigTabSkill{} for figure and table quality, while the baseline writes no table and scores \lmFigTabPoolLong{}.
After an internal review we decomposed the total by criterion, an exploratory analysis outside the protocol (\cref{tab:lm}, lower rows).
Without that criterion the lead is \lmNoFigM{} ([\lmNoFigLoM, \lmNoFigHiM]) under the main judge and \lmNoFigX{} ([\lmNoFigLoX, \lmNoFigHiX]) under the cross judge.
On reference presentation the skill scores lower (\lmRefPresSkill{} against \lmRefPresPoolLong{}); without both criteria the cross judge still sees a lead of \lmNoFigRefX{} ([\lmNoFigRefLoX, \lmNoFigRefHiX]) and the main judge \lmNoFigRefM{} ([\lmNoFigRefLoM, \lmNoFigRefHiM]).
Organization is level under the main judge (\TSQ{} \lmTsqM{}); the cross judge sees a lead in \TSQ{} (\lmTsqX{}) and \HDQ{} (\lmHdqX{}).
On DAS-Bench, then, a baseline given the same papers and told to write as much recovers most of the skill's lead, and the study table in the skill's template accounts for most of the rest. The pre-registered rule reads the total and passes; the decomposition shows what the total holds.
Against \textsc{NaiveRAG-Pool}, which writes less, the lead survives without the table criterion: \poolNoFigM{} ([\poolNoFigLoM, \poolNoFigHiM]) under the main judge and \poolNoFigX{} ([\poolNoFigLoX, \poolNoFigHiX]) under the cross judge.

\begin{table}[t]
  \centering
  \caption{\textbf{SurveyLens, 100 topics in ten disciplines.} Each component is scored 1--5. Paired differences are
  \textsc{Skill-Full} minus the baseline with 95\% bootstrap CIs. Benchmark judge: Qwen3-30B-A3B, the benchmark's
  configured model (two passes); cross judge: Qwen3.5-397B-A17B; discipline rubric: the benchmark's
  discipline-specific criteria, benchmark judge.}
  \label{tab:sl}
  \footnotesize
  \setlength{\tabcolsep}{3pt}
  \begin{tabular}{@{}llccc@{}}
    \toprule
    Judge, rubric & Comparison & Outline & Content & Reference \\
    \midrule
    \multirow{3}{*}{\shortstack[l]{Qwen3-30B,\\generic}} & \textsc{Skill-Full} & \slBjOutlineSkill & \slBjContentSkill & \slBjReferenceSkill \\
     & $-$ \textsc{Own} & \slBjOutlineDOwn{} [\slBjOutlineDOwnLo, \slBjOutlineDOwnHi] & \slBjContentDOwn{} [\slBjContentDOwnLo, \slBjContentDOwnHi] & \slBjReferenceDOwn{} [\slBjReferenceDOwnLo, \slBjReferenceDOwnHi] \\
     & $-$ \textsc{Pool} & \slBjOutlineDPool{} [\slBjOutlineDPoolLo, \slBjOutlineDPoolHi] & \slBjContentDPool{} [\slBjContentDPoolLo, \slBjContentDPoolHi] & \slBjReferenceDPool{} [\slBjReferenceDPoolLo, \slBjReferenceDPoolHi] \\
    \midrule
    \multirow{3}{*}{\shortstack[l]{Qwen3.5-397B,\\generic}} & \textsc{Skill-Full} & \slCjOutlineSkill & \slCjContentSkill & \slCjReferenceSkill \\
     & $-$ \textsc{Own} & \slCjOutlineDOwn{} [\slCjOutlineDOwnLo, \slCjOutlineDOwnHi] & \slCjContentDOwn{} [\slCjContentDOwnLo, \slCjContentDOwnHi] & \slCjReferenceDOwn{} [\slCjReferenceDOwnLo, \slCjReferenceDOwnHi] \\
     & $-$ \textsc{Pool} & \slCjOutlineDPool{} [\slCjOutlineDPoolLo, \slCjOutlineDPoolHi] & \slCjContentDPool{} [\slCjContentDPoolLo, \slCjContentDPoolHi] & \slCjReferenceDPool{} [\slCjReferenceDPoolLo, \slCjReferenceDPoolHi] \\
    \midrule
    \multirow{3}{*}{\shortstack[l]{Qwen3-30B,\\discipline}} & \textsc{Skill-Full} & \slDrOutlineSkill & \slDrContentSkill & \slDrReferenceSkill \\
     & $-$ \textsc{Own} & \slDrOutlineDOwn{} [\slDrOutlineDOwnLo, \slDrOutlineDOwnHi] & \slDrContentDOwn{} [\slDrContentDOwnLo, \slDrContentDOwnHi] & \slDrReferenceDOwn{} [\slDrReferenceDOwnLo, \slDrReferenceDOwnHi] \\
     & $-$ \textsc{Pool} & \slDrOutlineDPool{} [\slDrOutlineDPoolLo, \slDrOutlineDPoolHi] & \slDrContentDPool{} [\slDrContentDPoolLo, \slDrContentDPoolHi] & \slDrReferenceDPool{} [\slDrReferenceDPoolLo, \slDrReferenceDPoolHi] \\
    \bottomrule
  \end{tabular}
\end{table}

\subsection{The same agent without the skill}
\label{sec:noskill}

The baselines above are single generation calls. To measure what the skill adds to the agent that runs it, we ran the \textsc{Skill-Full} setup without the skill: the same Claude Code version (\nElevenCCVersion), generator, gateway, time limit and reading-mode line, with the search service exposed to the agent as tools and a prompt that asks for the survey and fixes the format of the reference list (\cref{app:prompts}).
We wrote down the comparison and the rule that reads it before any run (\cref{app:protocols}); one of the 30 sessions ended with a gateway error and was rerun once.

Two more things differ. The document parser is one of the skill's scripts, so the agent without the skill had none; it could still fetch pages and PDFs with Claude Code's own tools. Full text reached it for \nElevenFTPapers{} papers, in \nElevenFTSessions{} of its 30 sessions and \nElevenFTMax{} of them in one: \nElevenFTWeb{} as web pages, which Claude Code's fetch tool returns as a digest written by a model, and \nElevenFTPdf{} as PDFs it downloaded and converted to text. In \textsc{Skill-Full}, \fullShareMin--\fullShareMax\% of the evidence files came from full text (\cref{sec:ablation}).
And the two conditions were judged a week apart. The \textsc{Skill-Full} sessions ran on \nElevenSkillGenFirst{} and \nElevenSkillGenLast{} and were judged on \nElevenSkillJudged{}; the agent's sessions ran and were judged on \nElevenNoSkillDate{}, through the same gateway with the same judge models and configuration files.
The intervals below cover the choice of topics, not changes in the served judges between those dates. Judging the same surveys twice, one day apart, moved the mean total by \rejudgeMeanM{} under the main judge and \rejudgeMeanX{} under the cross judge (\cref{sec:variance}). We did not re-judge \textsc{Skill-Full} alongside the agent.

On DAS-Bench the agent without the skill scores \cEightNoSkillTotalM{} under the main judge, level with \textsc{Skill-Full} (\cref{tab:main}).
The skill's lead is \cEightDM{} (95\% CI [\cEightDLoM, \cEightDHiM]) under the main judge and \cEightDX{} ([\cEightDLoX, \cEightDHiX]) under the cross judge (\cref{tab:paired}).
The rule fixed in advance reads each judge on its own: under the main judge the two do not differ measurably, and the interval excludes a lead above \cEightDHiM{} points; under the cross judge the skill is ahead. The rule counts the skill as adding to the agent only when both judges agree, so it does not here.
In an exploratory split, outside the protocol, the cross judge's lead goes with the figure/table criterion: without it the two are level under the cross judge (\cEightNoFigX{}, [\cEightNoFigLoX, \cEightNoFigHiX]), and the agent alone leads under the main judge (\cEightNoFigM{}, [\cEightNoFigLoM, \cEightNoFigHiM]).
By family, also exploratory, the main judge rates the agent's organization higher (\TSQ{} \cEightTsqM{}, [\cEightTsqLoM, \cEightTsqHiM]) and the cross judge rates the skill's drafting higher (\HDQ{} \cEightHdqX{}, [\cEightHdqLoX, \cEightHdqHiX]).
The agent's surveys are shorter (median \cEightWordsNoSkill{} words against \cEightWordsSkill{}).

The clearer difference lies in the references, the secondary outcome of this comparison (\cref{tab:ci}). The agent writes its own list, as \textsc{NoRAG} does, with the search service at hand.
By our verifier its mean per-survey defect rate is \cEightVerNoSkill\% against \cEightVerSkill\% for the skill (\cEightVerD{} points, [\cEightVerLo, \cEightVerHi]), no measurable difference.
We repeated the label audit of \cref{sec:integrity} on the agent's entries: all \cEightAuditVerN{} sampled verified labels were right, the metadata-error label was right for \cEightAuditMetaTrue{} of \cEightAuditMetaN{}, and \cEightAuditNFExist{} of the \cEightAuditNFN{} not-found entries exist.
With the labels corrected, the agent's rate is \cEightCorrNoSkill\% against the skill's \cEightCorrSkill\% (\cEightCorrD{} points, [\cEightCorrLo, \cEightCorrHi]).
Of the \cEightAuditNFN{} audited not-found entries, \cEightAuditNFGone{} name works that do not exist and that do not appear in the search results the agent received; scaled to all its checked entries, about \cEightGoneNoSkill\% are invented (95\% Wilson interval [\cEightGoneLo, \cEightGoneHi]).
None of the skill's \cEightGoneSkillN{} audited not-found entries was invented; the upper end of a 95\% Wilson interval puts its rate at \cEightGoneSkillHi\% of its entries.
The two samples do not separate the rates (two-sided Fisher exact test on the audited counts, $p=\cEightFisherP$; the intervals and the test are exploratory).

\subsection{SurveyLens: ten disciplines}
\label{sec:surveylens}

\Cref{tab:sl} reports the three SurveyLens components on 100 topics.
Under the benchmark's judge, content saturates: every \textsc{Skill-Full} and \textsc{NaiveRAG-Pool} survey receives the maximum.
That judge separates our conditions mainly on the outline, and there the skill comes last: \slBjOutlineDPool{} (95\% CI [\slBjOutlineDPoolLo, \slBjOutlineDPoolHi]) against \textsc{NaiveRAG-Pool}, lower on \slBjOutlineDPoolL{} of 100 topics.
The cross judge and the discipline rubric agree on the direction (\slCjOutlineDPool{} and \slDrOutlineDPool{}).
The outline judge sees only the list of headings, and the skill's lists are flat: its themes are top-level sections with few subsections, placed after report-style front matter (a TL;DR and an at-a-glance table) that the judges' notes single out.

Content separates under the cross judge and the discipline rubric. The cross judge puts the skill ahead of \textsc{NaiveRAG-Own} by \slCjContentDOwn{} and of \textsc{NaiveRAG-Pool} by \slCjContentDPool{} ([\slCjContentDPoolLo, \slCjContentDPoolHi]); the discipline rubric, by \slDrContentDOwn{} and \slDrContentDPool{} (95\% CI [\slDrContentDPoolLo, \slDrContentDPoolHi]), ahead on \slDrContentDPoolW{} of 100 topics.
References depend on the judge.
The benchmark's judge rates the skill's references at \slBjReferenceSkill{}, against \slBjReferenceSurveyForge{} for SurveyForge, which cites computer-science papers on topics in other fields.
The cross judge places the skill below both baselines (\slCjReferenceDPool{} against \textsc{NaiveRAG-Pool}); its notes call the references relevant and deduct for formatting, above all for the \texttt{[venue unavailable]} that the skill's renderer prints when a search record has no venue.
The baselines' records lack a venue as often (\slVenueMissPool\% of cited records, against \slVenueMissSkill\% for the skill), but their renderer leaves the field out without a mark.
\Cref{sec:refine} returns to this.

Under the cross judge and the discipline rubric, \textsc{Skill-Full} and \textsc{NaiveRAG-Pool} both score above all nine systems on content.
Both use our generator, so this compares generators more than procedures.
Two of the nine systems, Gemini and Qwen deep research, were given the human survey's full title, and by the benchmark authors' own audit \slLeakGemini{} and \slLeakQwen{} of their 100 surveys cite that survey; their reference scores are not comparable with ours.
On SurveyBench (20 topics, \cref{app:surveybench}) the outline is lower too; content is below both baselines under the benchmark's default judge, and under \slcrossjudge{} ahead of \textsc{NaiveRAG-Own} and level with \textsc{NaiveRAG-Pool}.

\begin{table}[t]
  \centering
  \caption{\textbf{Reference integrity on DAS-Bench} (30 topics, up to 40 entries checked per survey against CrossRef
  and arXiv). \textsc{NoRAG} writes from memory; \textsc{Pool-Free} receives the skill's candidate papers but writes its
  own reference list; \textsc{NoSkill-Agent} is the same agent without the skill (\cref{sec:noskill}), which searches
  and writes its own list. Rows 2--4 are shares of all checked entries; the defective row is the mean of the per-survey
  rates (metadata error + not found), the pre-registered primary metric, so it need not equal the sum of rows 3 and 4.
  The label audit is exploratory for the first three columns and a secondary outcome fixed in advance for
  \textsc{NoSkill-Agent}.}
  \label{tab:ci}
  \small
  \begin{tabular}{@{}lcccc@{}}
    \toprule
    & \textsc{Skill-Full} & \textsc{NoRAG} & \textsc{Pool-Free} & \textsc{NoSkill-Agent} \\
    \midrule
    entries checked & \ciSkillChecked & \ciNoRagChecked & \ciPoolFreeChecked & \ciNoSkillChecked \\
    verified (\%) & \ciSkillVer & \ciNoRagVer & \ciPoolFreeVer & \ciNoSkillVer \\
    metadata error (\%) & \ciSkillMeta & \ciNoRagMeta & \ciPoolFreeMeta & \ciNoSkillMeta \\
    not found (\%) & \ciSkillNF & \ciNoRagNF & \ciPoolFreeNF & \ciNoSkillNF \\
    defective, mean per survey (\%) & \ciSkillDef & \ciNoRagDef & \ciPoolFreeDef & \cEightVerNoSkill \\
    \textsc{Skill-Full} $-$ baseline (pp) & --- & \ciDNoRag{} & \ciDPoolFree{} & \cEightVerD{} \\
    \quad 95\% CI & & [\ciDNoRagLo, \ciDNoRagHi] & [\ciDPoolFreeLo, \ciDPoolFreeHi] & [\cEightVerLo, \cEightVerHi] \\
    \midrule
    \multicolumn{5}{@{}l}{\textit{Labels audited by search agents, blind to condition and label}} \\
    defective, corrected (\%) & \cThreeCorrSkill & \cThreeCorrNoRag & \cThreeCorrPoolFree & \cEightCorrNoSkill \\
    \quad work does not exist (\%) & \cThreeGoneSkill & \cThreeGoneNoRag & \cThreeGonePoolFree & \cEightGoneNoSkill \\
    \textsc{Skill-Full} $-$ baseline (pp) & --- & \cThreeDNoRag{} & \cThreeDPoolFree{} & \cEightCorrD{} \\
    \quad 95\% CI & & [\cThreeDNoRagLo, \cThreeDNoRagHi] & [\cThreeDPoolFreeLo, \cThreeDPoolFreeHi] & [\cEightCorrLo, \cEightCorrHi] \\
    \bottomrule
  \end{tabular}
\end{table}

\subsection{Reference integrity}
\label{sec:integrity}

The ledger guarantees by construction that every reference is a record the search service returned.
No benchmark above tests that guarantee, because both naive baselines render their reference lists from records too.
We therefore add two conditions whose model writes reference metadata itself (\cref{tab:conditions}): \textsc{NoRAG}, which writes from memory, and \textsc{Pool-Free}, which sees the skill's candidate papers but types its own list. \Cref{tab:ci} also reports \textsc{NoSkill-Agent} (\cref{sec:noskill}), whose agent searches and writes its own list.
For every survey on DAS-Bench we check up to 40 reference entries against CrossRef and against arXiv records through DataCite.
A language model is asked to copy title, authors, year and identifiers from each entry without correcting them; since it does not always comply, an identifier counts only if it appears in the entry verbatim.
An entry is \emph{verified} if a record matches its title (a difflib similarity ratio of at least 0.90 on lowercased, accent-stripped titles), first author and year (within one) and no identifier in the entry points to another work; a \emph{metadata error} if the title matches but the author, the year or an identifier does not; and \emph{not found} if no record matches the title.

\Cref{tab:ci} gives the result.
\textsc{Skill-Full} has fewer defective entries than \textsc{NoRAG}: \ciSkillDef\% against \ciNoRagDef\% per survey, a difference of \ciDNoRag{} percentage points (95\% CI [\ciDNoRagLo, \ciDNoRagHi]), lower on \ciDNoRagW{} of 30 topics.
Against \textsc{Pool-Free} the difference is \ciDPoolFree{} points ([\ciDPoolFreeLo, \ciDPoolFreeHi]); the interval ends just below zero, and the difference comes from not-found entries.
A first audit, run with the comparison, drew \auditNF{} not-found entries at random from the three conditions, along with \auditVer{} verified and \auditMeta{} metadata-error entries, from the classes of the first verifier version (a not-found class depends only on the title, which the later fixes did not touch). LLM agents with web and bibliographic search checked them, blind to condition; an earlier version of this report called it a hand audit, but agents, not people, did the checking. \auditNFExist{} of the not-found entries exist; the other four (three not found, one uncertain) came from \textsc{Pool-Free}'s candidate pool and were copied verbatim.

After an internal review we audited the verifier's labels themselves, an exploratory analysis outside the protocol.
Search agents, again blind to condition and to the label, checked a stratified sample of \cThreeItems{} entries, up to 25 per condition and class, against bibliographic records.
All \cThreeVerN{} verified entries were right.
Most not-found entries exist: \cThreeNFExistSkill{} of \cThreeNFNSkill{} for the skill, \cThreeNFExistNoRag{} of \cThreeNFNNoRag{} for \textsc{NoRAG} and \cThreeNFExistPoolFree{} of \cThreeNFNPoolFree{} for \textsc{Pool-Free}.
A metadata-error label is right for \cThreeMetaTrueNoRag{} of \cThreeMetaNNoRag{} \textsc{NoRAG} entries, \cThreeMetaTruePoolFree{} of \cThreeMetaNPoolFree{} \textsc{Pool-Free} entries and \cThreeMetaTrueSkill{} of \cThreeMetaNSkill{} skill entries.
Weighting each label by its audited share of defective entries gives corrected rates of \cThreeCorrSkill\% for the skill, \cThreeCorrNoRag\% for \textsc{NoRAG} and \cThreeCorrPoolFree\% for \textsc{Pool-Free} (\cref{tab:ci}, lower rows). These rates take the verified labels as right; none of the \cThreeVerN{} audited was wrong, which bounds that error at \cThreeVerUpper\% (upper end of a 95\% Wilson interval).
The skill's lead over \textsc{NoRAG} survives the correction (\cThreeDNoRag{} points, [\cThreeDNoRagLo, \cThreeDNoRagHi]); its lead over \textsc{Pool-Free} does not (\cThreeDPoolFree{}, [\cThreeDPoolFreeLo, \cThreeDPoolFreeHi]).
Invented references are rare: no sampled skill entry names a work that does not exist, one sampled \textsc{NoRAG} entry does, and the two \textsc{Pool-Free} entries the agents could not find were copied from its candidate pool.
Most of what remains is wrong fields on real papers, \cThreeFieldNoRag\% of \textsc{NoRAG}'s entries against \cThreeFieldSkill\% of the skill's and \cThreeFieldPoolFree\% of \textsc{Pool-Free}'s (skill minus \textsc{Pool-Free} \cThreeFPoolFree{}, [\cThreeFPoolFreeLo, \cThreeFPoolFreeHi]).
The ledger takes that error out of the model's hands; the field errors left in the skill's lists come from the search records themselves, such as a scraped author order or a DOI that points to another work.

Two errors in our first verifier inflated the skill's defect rate; we found the first while reading the skill's error entries and the second while counting identifiers that resolve to nothing: the field extractor split author names into tokens, and it composed DOIs from publisher URLs that contained none.
We fixed both with rules applied to all conditions and re-ran the full comparison; \cref{app:protocols} reports all three versions.
Because both errors surfaced while we examined the skill's entries, the baselines' entries were not examined with the same care before the fixes; the label audit above examines all three conditions alike.

\paragraph{Numbers in the prose.}
The ledger does not reach what a sentence says about a paper; the evidence files are meant to.
Two exploratory analyses, run after the internal review, measure them.
The first uses \texttt{check}'s own number matching on every skill session: a survey states \cFourNums{} figures in sentences and table rows that cite papers, and \cFourInCited\% of them occur in the cited papers' evidence files, \cFourOther\% only in another paper's file and \cFourNone\% in none; \cFourNoFile\% sit in sentences whose cited papers have no evidence file.
Of the \cFourWarn{} warnings \texttt{check} reports per session, \cFourWarnFig{} concern figures and \cFourWarnNoId{} concern records without an identifier.
The second reads the papers themselves. Search agents, blind to condition, took sentences that cite one paper and state a figure, two per topic from the skill's first run and from \textsc{NaiveRAG-Pool}, and checked each figure against the cited paper, in full text for \cFourFullSkill{} of the skill's \cFourClaimsSkill{} sentences.
The skill writes \cFourDensSkill{} such sentences per survey and the baseline \cFourDensPool{} (none in \cFourZeroPool{} of 30 surveys), so the baseline sample holds only \cFourClaimsPool{}.
In \cFourErrSkill{} of the skill's \cFourClaimsSkill{} sentences (\cFourErrPctSkill\%, 95\% CI [\cFourErrLoSkill\%, \cFourErrHiSkill\%]) a figure is wrong: of \cFourNumsCheckedSkill{} figures, \cFourNumsMisSkill{} occur in the cited paper but measure something else, such as a count over all models given as one model's, or a prior result the paper quotes given as its own, and \cFourNumsAbsSkill{} does not occur.
Every wrong figure is in the cited paper's evidence file, so \texttt{check} passes it: the error lies in what the sentence says the figure measures, which a number match cannot see.
None of the baseline's \cFourVerifPool{} checkable sentences is wrong (95\% CI [\cFourErrLoPool\%, \cFourErrHiPool\%]); with \cFourPerKPool{} figures per 1{,}000 words of prose against the skill's \cFourPerKSkill{}, it rarely states a figure at all. The two samples differ in size and in figures per sentence, so they do not compare like for like.

\subsection{Full text versus abstracts}
\label{sec:ablation}

Reading full text where available does not produce a consistent gain on DAS-Eval.
Under the main judge \textsc{Skill-Full} is ahead of \textsc{Skill-Abs} by \dSkillAbsM{} (95\% CI [\dSkillAbsLoM, \dSkillAbsHiM]); under the cross judge the difference is \dSkillAbsX{} (95\% CI [\dSkillAbsLoX, \dSkillAbsHiX]).
Both judges give the abstract-only surveys a \emph{higher} citation score (\BSC{} difference \dSkillAbsBSCM{} and \dSkillAbsBSCX{}).
We first suspected the evaluator's evidence cards: a claim drawn from the body of a paper may not appear on a card distilled from its metadata record and would then be judged unsupported.
The criterion-level differences do not support this.
Under the main judge, claim support and faithfulness barely differ (\absSupportM{} and \absFaithM{}); the gap lies in multi-reference synthesis (\absSynthM{}) and above all in citation distribution balance (\absBalanceM{}), which the cross judge also marks as the largest (\absBalanceX{}).
The data fit a simpler account, though they do not establish it: \textsc{Skill-Full} cites fewer papers (\refsSkillFull{}--\refsSkillFullRthree{} per survey across runs) than \textsc{Skill-Abs} (\refsSkillAbs{}), and over all \balN{} skill sessions, surveys that cite more papers score higher on citation balance ($r=\balRM$ under the main judge, \balRX{} under the cross judge; an exploratory analysis after the internal review). The relation holds within \textsc{Skill-Full}'s \balFullN{} sessions (\balFullRM{} and \balFullRX{}), so it is not only the difference between the conditions; within \textsc{Skill-Abs}'s \balAbsN{} it is \balAbsRM{} and \balAbsRX{}. Time is not the constraint: the longest session took \wallMaxAll{} minutes of its three hours.
Full-text reading does raise organization and drafting under the main judge (\TSQ{} \dSkillAbsTSQM{}, \HDQ{} \dSkillAbsHDQM{}); the cross judge shows a smaller effect on \HDQ{} (\dSkillAbsHDQX{}) and none on \TSQ{} (\dSkillAbsTSQX{}).
On DAS-Eval, then, the benefit of full-text reading does not hold across judges, and full-text sessions cite fewer papers, which goes with lower citation balance.
The reading-mode instruction was followed: in \textsc{Skill-Abs} no session called the document parser and all evidence files came from abstracts, while in the three \textsc{Skill-Full} runs \fullShareMin--\fullShareMax\% of the evidence files came from full text.
Reading abstracts only also cut the cost per survey from \$\costFull{} to \$\costAbs{} and the time from \wallFull{} to \wallAbs{} minutes.
Whether full text makes individual claims more accurate is a question DAS-Eval cannot answer as designed: its evidence cards are structured per-paper extracts, so it checks whether a claim is consistent with what a paper reports overall, not whether it matches the passage it paraphrases.

\subsection{How much of a score is noise}
\label{sec:variance}

Aggregate scores are stable, and single-topic scores are not.
The main judge scored the 30 $r_1$ surveys twice, one day apart, with identical settings.
The two judgings differ in their mean total by \rejudgeMeanM{}, but their topic totals correlate at only $r=\rejudgeRM$, with a mean absolute difference of \rejudgeAbsM{} per topic (cross judge: \rejudgeMeanX{}, $r=\rejudgeRX$, \rejudgeAbsX{}).
Per topic, the standard deviation attributable to judging (\judgeSdM{} for the main judge) is of the same order as the standard deviation across the three generation runs (\genSdM{}); since each run was judged once, the latter includes judge noise, and removing it leaves about \genPureSdM{} for generation alone.
The two judges also disagree on individual topics: across conditions, their topic totals correlate at $r$ between \crossRMin{} and \crossRMax{}.
DAS-Eval therefore ranks systems reliably when averaged over the benchmark, as the original authors intended, but a single topic's score says little about that survey.
The DAS-Bench comparisons in this section are paired over topics and reported under both judges.

\subsection{Evaluation coverage}
\label{sec:coverage}

\begin{figure}[t]
  \centering
  \includegraphics[width=\linewidth]{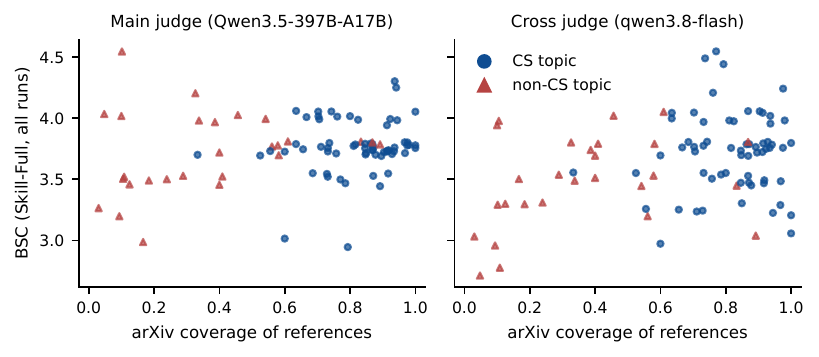}
  \caption{\textbf{\BSC{} rises with arXiv coverage under the cross judge ($r=\covBscRX$ over \covBscN{} surveys) and less under the main judge ($r=\covBscRM$), and the non-computer-science topics sit at low coverage.} The correlations are exploratory. Each point is one \textsc{Skill-Full} survey (three runs, 30 topics). The horizontal axis is the share of its references that map to an arXiv paper in DAS-2M, for which the \BSC{} judge receives an evidence card. \BSC{} takes steps of 0.25; points are jittered vertically by up to 0.06 so that they do not hide each other.}
  \label{fig:coverage}
\end{figure}

The share of a survey's references that the evaluator can check depends on the field.
For \textsc{Skill-Full}, \covCsSkillFull\% of the references on computer-science topics resolve to an arXiv identifier in DAS-2M, against \covNoncsSkillFull\% on the other topics.
On the non-computer-science topics, \textsc{Skill-Full} totals \SkillFullTotalNoncsM{} against \SkillFullTotalCsM{} on computer-science topics under the main judge, a small drop that hides a large change in what \BSC{} measures: with few evidence cards the rubric sends the judge to a neutral score (\cref{fig:coverage}).
Restricting every condition to the topics on which each of its runs has at least 20 evidence cards leaves \geSkillFullNM{} topics for \textsc{Skill-Full} and \geNaivePoolNM{} for \textsc{NaiveRAG-Pool}; on these topics they total \geSkillFullTotalM{} and \geNaivePoolTotalM{} under the main judge, a gap similar to the one on all topics, although the two topic sets differ.
\textsc{NaiveRAG-Own} keeps only \geNaiveOwnNM{} topics, too few for a separate estimate.

The rubric also does not bind the judges on low-coverage surveys.
It directs a neutral score when fewer than 20 claim contexts are assessable and forbids a 5 when evidence coverage is materially incomplete.
Of the \nLowCards{} \BSC{} judgments made with fewer than 20 evidence cards, \nRubricViol{} nevertheless award a 5 for claim support or faithfulness, across all conditions and both judges.
In one case a survey with a single evidence card received 5 on both criteria.
On such topics \BSC{} partly measures how the judge treats missing evidence, not how the survey cites.

\subsection{What the agent did, and what it cost}
\label{sec:process}

\Cref{tab:process} summarizes what the agent did in each run.
Across the three \textsc{Skill-Full} runs, a session issued 15--21 search calls on average, about five of them \texttt{deep\_search} backfills, and ingested 14--19 result files into the ledger.
Of the 156--181 papers that entered the ledger, the agent dropped 10--15 as off-topic and cited 46--51; the uncited remainder stays in the log.
It dispatched about 13 reader sub-agents, which wrote one evidence file per paper read.
Every session ran \texttt{check}. In \cSevenLoggedPass{} of \cSevenSessions{} sessions the log shows the final \texttt{check} reporting zero hard failures; in the other \cSevenHidden{} the agent piped the output through a filter that hid that line.
Re-run on the delivered files with the ledger code deployed during the runs, which received two fixes to how records are printed while they ran, \texttt{check} passes in all \cSevenRecheckPass{}: each delivered survey is exactly what the ledger renders from its draft, and each of its \cSevenEntries{} reference entries is the rendering of a ledger record.
An earlier version of this report said that \cSevenFlagged{} sessions skipped verification or delivered with open failures; our log parser had missed calls made through a shell variable and lines hidden by the agent's filters (\cref{app:protocols}).
A \textsc{Skill-Full} survey cost \$\costFull{} and took \wallFull{} minutes on average; a \textsc{Skill-Abs} survey cost \$\costAbs{} and took \wallAbs{} minutes.

\begin{table}[t]
  \centering
  \caption{\textbf{Process statistics of \skill{}}: means per session over 30 sessions per run (\dsflash{}). Search calls are counted from the executed shell commands and may undercount calls issued inside loops; ingested result files are counted from the ledger. The last two rows read the session log, where the agent sometimes filtered the output of its final \texttt{check}, and re-run \texttt{check} on the delivered files with the ledger code deployed during the runs.}
  \label{tab:process}
  \small
  \begin{tabular}{@{}lcccc@{}}
    \toprule
    & \multicolumn{3}{c}{\textsc{Skill-Full}} & \textsc{Skill-Abs} \\
    \cmidrule(lr){2-4}\cmidrule(l){5-5}
    Quantity per session & $r_1$ & $r_2$ & $r_3$ & $r_1$ \\
    \midrule
    Search calls, \texttt{deep\_search} in parentheses & 15.2 (5.0) & 15.4 (4.8) & 20.6 (4.5) & 18.4 (7.6) \\
    Result files ingested into the ledger & 13.8 & 14.6 & 19.2 & 19.6 \\
    Papers added to the ledger & 156 & 159 & 181 & 205 \\
    Papers dropped with a recorded reason & 14.9 & 13.6 & 9.5 & 15.8 \\
    Papers cited in the survey & 45.8 & 51.3 & 50.8 & 64.8 \\
    Reader sub-agents & 12.9 & 13.8 & 13.5 & 10.6 \\
    Evidence files: full text / abstract & 37.7 / 19.6 & 38.4 / 18.7 & 41.6 / 16.3 & 0.0 / 85.5 \\
    Warnings \texttt{check} reports on the delivered files & 20.0 & 26.1 & 25.1 & 24.3 \\
    Agent turns & 93 & 90 & 89 & 60 \\
    Wall time (min) & 31.8 & 27.2 & 24.0 & 13.9 \\
    Generation cost (USD) & 0.61 & 0.66 & 0.65 & 0.22 \\
    Final \texttt{check} shows zero hard failures in the log & 30/30 & 29/30 & 26/30 & 28/30 \\
    Delivered file passes \texttt{check} when re-run & 30/30 & 30/30 & 30/30 & 30/30 \\
    \bottomrule
  \end{tabular}
\end{table}

\section{Refining the Skill from Its Own Traces}
\label{sec:refine}

The evaluations of \cref{sec:results} locate the first version's weaknesses: flat outlines behind report-style front matter, and reference lists that print \texttt{[venue unavailable]}.
They also leave behind a record of how the agent worked on every topic.
We refine the skill offline from that record with SkillRefiner~\citep{openhands2026skillrefiner}, which turns labeled execution traces into edits of a skill file, and test the result on topics whose traces took no part in the refinement.
Two facts bound what this section shows. The method's proposals reached the skill through edits we wrote by hand (\cref{sec:refine-found}). And its main diagnoses, flat outlines and report-style front matter, were already visible in the scores above. The held-out test therefore shows that the edits work; it does not show that the traces found what the scores missed.

\subsection{Corpus, labels and held-out topics}
\label{sec:refine-corpus}

Before converting any trace, we drew held-out topics with a fixed seed: \hoDas{} DAS-Bench topics (four from computer science, two from other fields), \hoSl{} SurveyLens topics (two per discipline) and \hoSb{} SurveyBench topics.
No trace of a held-out topic enters the corpus.
The corpus holds the remaining \srTraces{} \dsflash{} runs of v1: three full-text runs and one abstract-only run on each of 24 DAS-Bench topics, and one run on each of 80 SurveyLens and 16 SurveyBench topics.

A run counts as a failure on DAS-Bench when its total is below \textsc{NaiveRAG-Pool-Long}'s; on SurveyLens when its outline score is 3 or lower or its discipline-rubric content is below \textsc{NaiveRAG-Pool}'s; and on SurveyBench when its overall score is below \textsc{NaiveRAG-Pool}'s.
This gives \srPass{} successes and \srFail{} failures.
We fixed this rule, and the feedback attached to failures, before reading any output of the method.
Each failing trace ends with the scorer's feedback: the scores that made it a failure next to the baseline's, the judge's rationales for its lowest-scoring criteria, and the survey's length and heading counts.
A trace keeps the main agent's messages and tool calls, with tool results cut to 1{,}500 characters, so that it fits the summarizer's context.
The refinement model is the method's default, \texttt{gpt-5.4-mini}; for embeddings we use \texttt{text-embedding-3-small} in place of the default local model.

\subsection{What SkillRefiner found, and how its lessons were applied}
\label{sec:refine-found}

SkillRefiner summarized the traces, clustered the summaries, and proposed one edit per cluster.
Its evidence gate rejected \srNegRejected{} of \srNegProps{} failure-derived proposals. The final merge received \srPosClusters{} success clusters and \srNegClusters{} failure clusters; summaries that the clustering left unassigned were left out.
Most failure clusters diagnose structure, not sourcing: report-style front matter (a TL;DR and an at-a-glance table) promoted to top-level sections, a flat list of themes without subsections, and a structure that followed the search results instead of an argument.
Others ask for a claim-to-evidence map before drafting, and for distrust of truncated abstracts in abstract-only runs.
The success clusters reinforce habits of the better runs: a probe search before the parallel round, a written coverage audit per facet, and a manifest of the selected papers.

The method's last step merges all proposals into a new skill file.
Here the merge rewrote the \srSeedBytes{}-byte skill into \srMergedBytes{} bytes and dropped its operating instructions: the ledger commands, the citation syntax and the checks are gone, so an agent could no longer run the skill's scripts.
We did not deploy it.
Instead we applied the cluster proposals to the original file by hand, as seven targeted edits that keep every command, each traced to the clusters behind it (\cref{app:refine-edits}).
The main ones add a step that locks a hierarchical outline and a claim map before any prose, and change the template: the survey opens with the introduction, whose first paragraph states the bottom line in bold; each theme splits into subsections; the per-paper table moves to an appendix.
We call the result v2.

\begin{table}[t]
  \centering
  \caption{\textbf{Held-out topics: first version (v1) and refined version (v3) against the same-model baselines}
  (\hoSl{} SurveyLens topics whose traces stayed out of the refinement corpus; paired differences with 95\% bootstrap CIs).
  We wrote v3's \texttt{fill} step after seeing v2's results on these topics, so the reference rows are not a clean held-out
  test (\cref{sec:refine-results}). The \textsc{Pool} baseline here received v1's candidate papers. Qwen3-30B with the
  generic rubric is the benchmark's judge of the text, Qwen3.5-397B the cross judge, and Qwen3-30B with the discipline
  rubric the discipline rubric.}
  \label{tab:refine}
  \small
  \setlength{\tabcolsep}{4pt}
  \begin{tabular}{@{}lllcc@{}}
    \toprule
    Judge, rubric & Component & Comparison & v1 & v3 \\
    \midrule
    \multirow{2}{*}{Qwen3-30B, generic} & \multirow{2}{*}{outline} & $-$ \textsc{Own} & \haBjOutlineVOneOwn{} [\haBjOutlineVOneOwnLo, \haBjOutlineVOneOwnHi] & \haBjOutlineVThreeOwn{} [\haBjOutlineVThreeOwnLo, \haBjOutlineVThreeOwnHi] \\
     &  & $-$ \textsc{Pool} & \haBjOutlineVOnePool{} [\haBjOutlineVOnePoolLo, \haBjOutlineVOnePoolHi] & \haBjOutlineVThreePool{} [\haBjOutlineVThreePoolLo, \haBjOutlineVThreePoolHi] \\ \addlinespace
    \multirow{2}{*}{Qwen3.5-397B, generic} & \multirow{2}{*}{outline} & $-$ \textsc{Own} & \haCjOutlineVOneOwn{} [\haCjOutlineVOneOwnLo, \haCjOutlineVOneOwnHi] & \haCjOutlineVThreeOwn{} [\haCjOutlineVThreeOwnLo, \haCjOutlineVThreeOwnHi] \\
     &  & $-$ \textsc{Pool} & \haCjOutlineVOnePool{} [\haCjOutlineVOnePoolLo, \haCjOutlineVOnePoolHi] & \haCjOutlineVThreePool{} [\haCjOutlineVThreePoolLo, \haCjOutlineVThreePoolHi] \\ \addlinespace
    \multirow{2}{*}{Qwen3-30B, discipline} & \multirow{2}{*}{outline} & $-$ \textsc{Own} & \haDrOutlineVOneOwn{} [\haDrOutlineVOneOwnLo, \haDrOutlineVOneOwnHi] & \haDrOutlineVThreeOwn{} [\haDrOutlineVThreeOwnLo, \haDrOutlineVThreeOwnHi] \\
     &  & $-$ \textsc{Pool} & \haDrOutlineVOnePool{} [\haDrOutlineVOnePoolLo, \haDrOutlineVOnePoolHi] & \haDrOutlineVThreePool{} [\haDrOutlineVThreePoolLo, \haDrOutlineVThreePoolHi] \\ \addlinespace
    \multirow{2}{*}{Qwen3-30B, discipline} & \multirow{2}{*}{content} & $-$ \textsc{Own} & \haDrContentVOneOwn{} [\haDrContentVOneOwnLo, \haDrContentVOneOwnHi] & \haDrContentVThreeOwn{} [\haDrContentVThreeOwnLo, \haDrContentVThreeOwnHi] \\
     &  & $-$ \textsc{Pool} & \haDrContentVOnePool{} [\haDrContentVOnePoolLo, \haDrContentVOnePoolHi] & \haDrContentVThreePool{} [\haDrContentVThreePoolLo, \haDrContentVThreePoolHi] \\ \addlinespace
    \multirow{2}{*}{Qwen3.5-397B, generic} & \multirow{2}{*}{reference} & $-$ \textsc{Own} & \haCjReferenceVOneOwn{} [\haCjReferenceVOneOwnLo, \haCjReferenceVOneOwnHi] & \haCjReferenceVThreeOwn{} [\haCjReferenceVThreeOwnLo, \haCjReferenceVThreeOwnHi] \\
     &  & $-$ \textsc{Pool} & \haCjReferenceVOnePool{} [\haCjReferenceVOnePoolLo, \haCjReferenceVOnePoolHi] & \haCjReferenceVThreePool{} [\haCjReferenceVThreePoolLo, \haCjReferenceVThreePoolHi] \\ \addlinespace
    \multirow{2}{*}{Qwen3-30B, discipline} & \multirow{2}{*}{reference} & $-$ \textsc{Own} & \haDrReferenceVOneOwn{} [\haDrReferenceVOneOwnLo, \haDrReferenceVOneOwnHi] & \haDrReferenceVThreeOwn{} [\haDrReferenceVThreeOwnLo, \haDrReferenceVThreeOwnHi] \\
     &  & $-$ \textsc{Pool} & \haDrReferenceVOnePool{} [\haDrReferenceVOnePoolLo, \haDrReferenceVOnePoolHi] & \haDrReferenceVThreePool{} [\haDrReferenceVThreePoolLo, \haDrReferenceVThreePoolHi] \\ \addlinespace
    \bottomrule
  \end{tabular}
\end{table}

\subsection{Held-out results}
\label{sec:refine-results}

\paragraph{v2.}
The pre-registered rule calls a version an improvement over v1 when three conditions hold: the SurveyLens outline difference under the benchmark's judge has a 95\% CI lower bound above 0; no SurveyLens component under any judge configuration has a CI upper bound below 0, which would count as a regression; and the mean DAS-Bench total under the main judge falls by no more than 0.1.
On the \hoSl{} held-out SurveyLens topics, v2 raises the outline score over v1 under all three judge configurations: by \hoVTwoBjOutline{} (95\% CI [\hoVTwoBjOutlineLo, \hoVTwoBjOutlineHi]) under the benchmark's judge, \hoVTwoCjOutline{} under the cross judge and \hoVTwoDrOutline{} under the discipline rubric.
Content does not move.
The cross judge's reference score, however, changes by \hoVTwoCjReference{} ([\hoVTwoCjReferenceLo, \hoVTwoCjReferenceHi]), which our pre-registered rule counts as a regression, so v2 does not qualify as an improvement.
In every topic where that score fell, the judge rated the references as relevant and deducted for the share of \texttt{[venue unavailable]} entries, which was \hoVOneVenueNASl\% for v1 and \hoVTwoVenueNASl\% for v2 on these topics and varies by up to half between the two versions on a single topic, because each run selects different papers.
The placeholder comes from the search records and the renderer, which the skill's prose cannot change.

\paragraph{From v2 to v3.}
v3 adds one step before rendering, \texttt{fill}: for each cited entry without a venue, it looks the paper up in CrossRef, by its DOI if it has one and otherwise by title, accepting a title match only when title (similarity at least 0.95), first author and year (within one) all agree.
It fills empty fields only and logs each fill as a revision with CrossRef as its source, so the ledger's rule that corrections come from an authoritative record still holds; an entry CrossRef cannot match keeps its placeholder.
We wrote \texttt{fill} to answer the cross judge's deduction, after seeing v2's result on these topics, and tried it on copies of the v2 ledgers for the \hoSl{} SurveyLens topics before any v3 run: the share of entries without a venue fell from \fillDryBefore\% to \fillDryAfter\%.
v3's held-out test is therefore weaker than one on fresh topics would be.
\texttt{fill} changes bibliographic fields only: the venue, and the DOI when it matched by title. It can attach a wrong venue or DOI when a title match is wrong; in that trial we compared, for the \fillDryTitleMatches{} title matches, the DOI's publisher prefix with the record's web address: \fillDryConsistent{} agreed, \fillDryUnmapped{} could not be checked, and of the \fillDryInconsistent{} that disagreed all but \fillDryDoubtful{} were known legacy prefixes.

\paragraph{v3.}
Against v1, v3 raises the outline score by \hoVThreeBjOutline{} ([\hoVThreeBjOutlineLo, \hoVThreeBjOutlineHi]), \hoVThreeCjOutline{} ([\hoVThreeCjOutlineLo, \hoVThreeCjOutlineHi]) and \hoVThreeDrOutline{} ([\hoVThreeDrOutlineLo, \hoVThreeDrOutlineHi]) under the three judge configurations, and the SurveyLens cross judge's reference score by \hoVThreeCjReference{} ([\hoVThreeCjReferenceLo, \hoVThreeCjReferenceHi]).
No component falls significantly; the closest is that judge's content score, where one topic lost one point and the interval's upper end is 0.00.
On the \hoDas{} held-out DAS-Bench topics the total moves by \hoVThreeDasTotalM{} under DAS-Bench's main judge and \hoVThreeDasTotalX{} under its cross judge; the protocol reports these as per-topic differences and means, since \hoDas{} topics are too few for an interval.
v3 meets the pre-registered rule. This is the rule's second use on these topics: v2 failed it, and we wrote \texttt{fill} after seeing why.
v3 differs from v2 where \texttt{fill} acts: the cross judge's reference score rises by \hoVTwoThreeCjRef{} ([\hoVTwoThreeCjRefLo, \hoVTwoThreeCjRefHi]) and the discipline rubric's by \hoVTwoThreeDrRef{}, while outline and content stay where v2 left them.
The surveys carry the edits (\cref{app:examples} shows the v1 and v3 outlines of one topic): \hoVThreeHthree{} third-level headings per survey against \hoVOneHthree{} for v1, no TL;DR heading where v1 had \hoVOneTldr{} of \hoN{}, an outline file in \hoVThreeOutlineMd{} of \hoN{} runs, a \texttt{fill} call in \hoVThreeFill{} of \hoN{}, and \hoVThreeVenueNASl\% of entries without a venue on the SurveyLens topics against \hoVOneVenueNASl\%.
A v3 survey costs \$\vThreeCost{} and takes \vThreeWall{} minutes on average; v1 cost \$\vOneHoCost{} and took \vOneHoWall{} minutes on the same topics (the DAS-Bench figures in \cref{sec:process} differ because the topic sets differ).

\paragraph{Is the outline gain heading depth?}
SurveyLens's outline judge sees only the headings, and the edits added third-level headings, so after the internal review we tested, under a rule fixed in advance, whether depth alone earns the gain.
Two mechanical edits leave the body text unchanged. v1-split gives every paragraph of v1's undivided sections a heading made of its first ten words, which gives \cSixHthreeSplit{} third-level headings per survey against v3's \cSixHthreeVThree{}; v3-flat turns v3's third-level headings into bold lead-ins.
\Cref{tab:c6} gives every cell.
Under the benchmark's judge, v1-split moves the outline score by \cSixSplitBj{} ([\cSixSplitBjLo, \cSixSplitBjHi]), \cSixShareBj\% of v3's gain of \cSixVThreeBj{}. The rule reads an interval that contains 0 as no rise; this interval still allows one of up to \cSixSplitBjHi{} points, about half of v3's gain. v3-flat leaves v3's score where it was (\cSixFlatBj{}, [\cSixFlatBjLo, \cSixFlatBjHi]).
The cross judge scores v1-split below v1 (\cSixSplitCj{}, [\cSixSplitCjLo, \cSixSplitCjHi]) and v3-flat level with v3 (\cSixFlatCj{}, [\cSixFlatCjLo, \cSixFlatCjHi]).
Under the discipline rubric mechanical headings earn points: v1-split gains \cSixSplitDr{} ([\cSixSplitDrLo, \cSixSplitDrHi]), \cSixShareDr\% of v3's \cSixVThreeDr{}, and v3-flat loses \cSixFlatDrAbs{} points ([\cSixFlatDrLo, \cSixFlatDrHi]), most of v3's gain.
Under the two generic configurations, then, v3's gain survives the removal of its third level and comes from its top-level organization; under the discipline rubric the third level carries most of it, and headings added mechanically recover a quarter.
v1-split's headings are sentence fragments, so the control mixes depth with heading quality, and the cross judge's lower score fits either reading.

\begin{table}[t]
  \centering
  \caption{\textbf{Heading-depth control on the \hoSl{} held-out SurveyLens topics:} outline score differences, paired
  over topics, with 95\% bootstrap CIs. v1-split adds a heading made of its first ten words to every paragraph of v1's
  undivided sections; v3-flat turns v3's third-level headings into bold lead-ins; the body text is unchanged in both.
  Qwen3-30B with the generic rubric is the benchmark's judge, Qwen3.5-397B the cross judge, and Qwen3-30B with the
  discipline rubric the discipline rubric of the text. The primary comparison, fixed in advance, is v1-split $-$ v1
  under the benchmark's judge.}
  \label{tab:c6}
  \small
  \begin{tabular}{@{}lccc@{}}
    \toprule
    Judge, rubric & v3 $-$ v1 & v1-split $-$ v1 & v3-flat $-$ v3 \\
    \midrule
    Qwen3-30B, generic & \cSixVThreeBj{} [\cSixVThreeBjLo, \cSixVThreeBjHi] & \cSixSplitBj{} [\cSixSplitBjLo, \cSixSplitBjHi] & \cSixFlatBj{} [\cSixFlatBjLo, \cSixFlatBjHi] \\
    Qwen3.5-397B, generic & \cSixVThreeCj{} [\cSixVThreeCjLo, \cSixVThreeCjHi] & \cSixSplitCj{} [\cSixSplitCjLo, \cSixSplitCjHi] & \cSixFlatCj{} [\cSixFlatCjLo, \cSixFlatCjHi] \\
    Qwen3-30B, discipline & \cSixVThreeDr{} [\cSixVThreeDrLo, \cSixVThreeDrHi] & \cSixSplitDr{} [\cSixSplitDrLo, \cSixSplitDrHi] & \cSixFlatDr{} [\cSixFlatDrLo, \cSixFlatDrHi] \\
    \bottomrule
  \end{tabular}
\end{table}

\paragraph{Against the baselines.}
\Cref{tab:refine} compares both versions with the same-model baselines on the held-out SurveyLens topics.
v1's outline deficit is gone: v3 is indistinguishable from \textsc{NaiveRAG-Pool} under the benchmark's judge (\haBjOutlineVThreePool{}, [\haBjOutlineVThreePoolLo, \haBjOutlineVThreePoolHi]) and the cross judge (\haCjOutlineVThreePool{}, [\haCjOutlineVThreePoolLo, \haCjOutlineVThreePoolHi]), and ahead under the discipline rubric (\haDrOutlineVThreePool{}, [\haDrOutlineVThreePoolLo, \haDrOutlineVThreePoolHi]).
The content lead under the discipline rubric stays (\haDrContentVThreePool{}), and under the cross judge v3's references now score above \textsc{NaiveRAG-Pool}'s (\haCjReferenceVThreePool{}, [\haCjReferenceVThreePoolLo, \haCjReferenceVThreePoolHi]).
On the held-out DAS-Bench topics v3 leads \textsc{NaiveRAG-Pool-Long} by \haDasMVThreePoolLong{} under the main judge, ahead on \haDasMVThreePoolLongW{} of \hoDas{} topics, where v1 led by \haDasMVOnePoolLong{}; under the cross judge v3 leads by \haDasXVThreePoolLong{}, ahead on \haDasXVThreePoolLongW{} of \hoDas{}.
On the \hoSb{} held-out SurveyBench topics, scored by \slcrossjudge{}, v3's outline scores against \textsc{NaiveRAG-Pool}'s are \haSbOutline{}: below on \haSbBelow{} of \hoSb{}, so the structural parity is a SurveyLens result.
Two caveats apply.
The \textsc{Pool} baselines were built from v1's candidate papers, not v3's, so on these topics they share v3's search service and generator but not its pool.
And every held-out topic has a single v3 run, so a per-topic difference mixes the change in the skill with generation noise; the paired intervals over \hoSl{} topics guard against reading that noise as an effect.

\paragraph{Reference integrity.}
On the \hbN{} held-out DAS-Bench and SurveyLens surveys, the verifier of \cref{sec:integrity} finds fewer metadata errors in v3's lists than in v1's (part of the drop may come from the DOIs \texttt{fill} adds, which the verifier then confirms): \hbMetaVThree\% of checked entries per survey against \hbMetaVOne\%, a difference of \hbMetaD{} points (95\% CI [\hbMetaLo, \hbMetaHi]).
The share of defective entries does not change (\hbDefVThree\% against \hbDefVOne\%), because not-found entries, which mostly measure the verifier's source coverage, move the other way within noise (\hbNFVThree\% against \hbNFVOne\%).
These are the verifier's labels. The label audit of \cref{sec:integrity} found only \cThreeMetaTrueSkill{} of \cThreeMetaNSkill{} of v1's metadata-error labels right, and we did not audit v3's, so the difference may lie in the labels rather than in the references.

\section{A Submission-Grade Mode}
\label{sec:submode}

On the held-out SurveyLens topics a v3 survey has a median of \smVThreeWords{} words and \smVThreeRefs{} references; the human surveys that SurveyLens pairs with the same topics have \smHumanWords{} words and \smHumanRefs{} references.
Users who want a draft at that scale can ask for a submission-grade mode (v4).
It adds a separate procedure, loaded only for such requests, and two scripts.
The procedure fixes a scope with inclusion criteria before searching; runs at most three logged search rounds and states the counts per round; selects 30 to 40 core papers with their full-text availability in view; tries to read every core paper in full; writes a methods section whose numbers come from the ledger; and ends with a handoff list for the author.
That list names what the draft cannot settle: core papers that could not be read in full, claims that rest on abstracts alone, accepted check warnings, the closest prior surveys and the novelty the draft claims against them, and a disclosure of AI assistance to adapt.
One script computes the methods section's counts from the ledger and draws a taxonomy figure and a timeline from the outline and the ledger, so that neither figure can show a paper the survey does not cite.
The other finds open full text for a paper: an arXiv PDF, a copy in the open-access subset of Europe PMC, which it converts from JATS XML without the parsing queue, or a publisher PDF.

We tested the mode as an engineering change, without a protocol and not as a quality claim: three topics (computer science, biology, nanomedicine), one run each, scored by \smChecks{} automatic checks (\cref{tab:submode}).
The checks require at least 100 references and 12{,}000 to 22{,}000 words, an abstract, a methods section that states the ledger's count of cited papers, both figures written and embedded, at least five themes and ten subsections, a handoff list, a scope file and a search log of at least 20 calls, a clean citation check, at most 25\% of references without a venue, and at least 25 core papers read in full.
Given the same prompt, v3 passes \smOldItOne{} of them; the first iteration of v4 passed \smNewItOne{}.
Its transcripts showed why core reading fell short in the two paywalled fields: a core paper's first parse was cut off by the shell's default timeout, the agent then built its own downloader, and the core had been chosen without regard to which papers could be fetched; it also searched for five rounds and ran short of time for reading.
In that iteration the generation script also deleted the figure files after each session, so its figure check counts a figure when the session log shows it written.
The second iteration caps the search at three rounds, chooses the core with its full-text routes in view, and adds the Europe PMC route.
It passes \smNewItTwo{} checks and reads \smCoreFullTwo{} core papers in full; its drafts have \smSizesTwo{}.
The one failure is the nanomedicine draft's length.
In two of the three runs the agent also chose more core papers than the procedure's 40, and two drafts cite more papers than its upper target of 200.
The second iteration was designed on the same three topics it was tested on.
Three topics cannot show that these drafts are better surveys; they show that the mode's steps run as written.
None of its drafts is a paper ready to submit unchanged, and the handoff list says so.

\begin{table}[t]
  \centering
  \caption{\textbf{Submission-grade mode: automatic checks on three topics} (computer science, biology,
  nanomedicine; one run each). The 13 checks cover size, structure, methods section, figures, handoff list,
  search log, citation check, venue completeness and core full-text reading. v3 receives the same prompt and has no such mode.}
  \label{tab:submode}
  \small
  \begin{tabular}{@{}lccc@{}}
    \toprule
    & checks passed (CS / bio / nano) & core papers read in full & wall time (min) \\
    \midrule
    v3, same prompt & \smOldItOne & --- & --- \\
    v4, first iteration & \smNewItOne & \smCoreFullOne & \smWallOne \\
    v4, second iteration & \smNewItTwo & \smCoreFullTwo & \smWallTwo \\
    \bottomrule
  \end{tabular}
\end{table}

\section{Discussion and Limitations}
\label{sec:discussion}

\paragraph{What the ledger guarantees.}
By construction, every reference in an \skill{} survey is a record returned by the search service. The construction depends on the agent rendering the file and leaving it alone; re-running \texttt{check} on all \cSevenSessions{} delivered DAS-Bench surveys found no reference from outside the ledger (\cref{sec:process}).
Measured against the same model writing references from memory, the skill's lists carry fewer defective entries, by our verifier and after an audit of its labels, and no sampled entry was invented (\cref{sec:integrity}). Against a model that writes its own reference list from the same search records, the corrected rates do not differ: the verifier's apparent lead came from that model's not-found entries, which the audit found to be real papers copied from its candidate pool. Against the same agent working without the skill, with the search service at hand, the skill's lists carry fewer defective entries after the audit (\cref{sec:noskill}). In our samples the agent invented about \cEightGoneNoSkill\% of its entries and the skill none, but the samples cannot separate the two rates. The gap appears in the agent session and not in the single call. The agent comparison removes the whole procedure, not the ledger alone, so we cannot assign the gap to the ledger.
The guarantee concerns provenance, not truth.
A record can be mis-scraped at the source, and the skill passes such errors through unless the agent runs \texttt{revise}, which replaces a record from CrossRef; \texttt{fill} only fills empty fields: a missing venue, and a DOI when it matches by title. v3's lists have fewer metadata errors than v1's, but v3 also cites different papers, and we did not separate the two effects.
The prose can still attribute to a real paper a claim it does not make.
Of the figures the skill states in sentences that cite papers, \cFourInCited\% occur in the cited papers' evidence files. Still, \cFourErrPctSkill\% of the sampled numeric sentences get a figure wrong: \cFourNumsMisSkill{} wrong figures occur in the cited paper with another meaning, and \cFourNumsAbsSkill{} is in the evidence file but not in the paper. \texttt{check}, which matches numbers rather than propositions, passed all of them (\cref{sec:integrity}).

\paragraph{What the procedure adds to the agent.}
On DAS-Bench the main judge scores the agent's surveys as high as the skill's, and the cross judge puts the skill \cEightDX{} ahead, a lead that goes with the figure/table criterion (\cref{sec:noskill}). The agent's surveys are shorter, organized at least as well under the main judge and drafted less well under the cross judge.
The skill's lead over the single-call baselines is therefore mostly the agent's.
The case for the skill rests on its references and on the record it leaves, the ledger, the evidence files and the check, not on benchmark scores; we have not measured whether a reader trusts or uses that record.

\paragraph{Judges reward length.}
Within the DAS-Bench baselines, longer surveys score higher on organization and drafting under the cross judge, and under the main judge for \textsc{NaiveRAG-Own}, and a baseline told to write as much as the skill recovers most of the skill's lead; a single formatting criterion, which rewards the skill's study table, holds most of the rest (\cref{sec:lengthmatched}). This is the length bias known from preference evaluation~\citep{hu2025explaining}, shown here on survey benchmarks; what is ours is the size of the effect against a length-matched baseline.
SurveyLens's outline judge sees the list of headings and nothing else. Headings added mechanically, with the text unchanged, earn \cSixShareBj\% of the refined skill's outline gain under the benchmark's judge, an amount its interval does not separate from zero, and \cSixShareDr\% under the discipline rubric; the cross judge scores them lower (\cref{tab:c6}). Those headings are sentence fragments, so the control does not separate depth from heading quality. Whether v3's outlines serve a reader better, no human has judged.
We read these benchmarks component by component and against a length-matched baseline, and we recommend the same to anyone comparing survey systems with them.

\paragraph{Judges read a missing venue as poor formatting.}
v1 printed \texttt{[venue unavailable]} when a search record had no venue, so that a reader could see the gap.
The baselines' renderer left the field out, although their records lack a venue about as often. On SurveyLens the cross judge's reference notes mention a missing venue for \slNoteVenueSkill{} of 100 skill surveys and for \slNoteVenuePool{} and \slNoteVenueOwn{} of the baselines' (an exploratory count).
v3 fills venues from CrossRef where an authoritative record exists and keeps the mark where none does.
A benchmark that scores reference formatting from the rendered list cannot tell an honest placeholder from a missing field; it would be better served by checking references against bibliographic sources, as \cref{sec:integrity} does.

\paragraph{Evaluation coverage depends on arXiv.}
The \BSC{} judge builds its evidence cards from DAS-2M, an arXiv-only metadata lake.
On topics whose literature lives in journals, most citations have no card, and the rubric then directs the judge to a neutral score.
The citation family therefore measures different things on different topics: citation quality where coverage is high, and mostly the absence of evidence where it is low.
The judges do not always follow the rule: \nRubricViol{} of \nLowCards{} low-coverage \BSC{} judgments award the maximum score for claim support or faithfulness, which the rubric forbids (\cref{sec:coverage}).
Our own reference verifier shares a milder form of the problem: with CrossRef and arXiv records only, most of the entries it could not find turned out to exist.

\paragraph{Judges.}
On DAS-Bench our main judge is the model and configuration of the original benchmark, served by a commercial gateway rather than the authors' FP8 deployment, and our cross judge replaces the original one, which the gateway does not offer.
On SurveyLens we use the benchmark's configured model in the release our gateway serves.
Re-judging the same surveys with the same judge changes aggregate scores by at most \rejudgeMeanX{} but correlates only at $r=\rejudgeRM$--$\rejudgeRX$ per topic (\cref{sec:variance}).
We therefore base conclusions on paired differences over many topics, report every judge, say where judges disagree, and treat single-topic scores as noisy.

\paragraph{The refinement.}
Five limits apply to \cref{sec:refine}.
First, the held-out topics were scored for v2 before we wrote \texttt{fill}, so v3's test on them is weaker than a test on fresh topics. Every other evaluated topic of the three benchmarks contributed traces; fresh topics could be drawn from the human surveys SurveyLens releases but does not evaluate, and we did not draw them.
Second, each held-out topic has one v3 run.
Third, SkillRefiner's merged skill could not be used; its lessons reached the skill through edits we made by hand, each traced to its clusters, so the result depends on our reading of the proposals as well as on the method.
Fourth, the weaknesses SkillRefiner named most often were already visible in the scores of \cref{sec:results}. We ran no control that edits the skill from those scores alone, so the gain does not show that the traces add a diagnosis the scores lack.
Fifth, our labels define failure mostly relative to same-model baselines (the SurveyLens outline rule is an absolute threshold) and compare single topics, whose scores are noisy (\cref{sec:variance}); our embedding model differs from the method's default.

\paragraph{Protocol deviations.}
DAS-Bench's frozen candidate pools are not public, so all our systems retrieve their own literature and our absolute DAS-Bench scores are not comparable with the published leaderboard.
Our baselines are deliberately simple and share the skill's retrieval and generator. We ran the same agent without the skill, the paired design SkillsBench uses to measure what a skill adds~\citep{li2026skillsbench} (\cref{sec:noskill}), but not an existing survey pipeline with our generator.
We re-judged other systems only on SurveyLens, where the benchmark releases the outputs of nine; two of them saw the withheld human survey's title. DAS-Bench leaderboard rows are quoted for scale only.
\Cref{app:protocols} lists every deviation from our own protocols.

\paragraph{Scope.}
We evaluate one generator (\dsflash{}) at scale. \opus{} ran only in a two-topic pilot, where its DAS-Bench totals under the main judge were \opusAM{} and \opusBM{} against \opusDsAM{} and \opusDsBM{} for \dsflash{} on the same topics (cross judge \opusAX{} and \opusBX{} against \opusDsAX{} and \opusDsBX{}): two topics show no direction, and whether the skill's gains hold for other generators is untested.
\skill{} runs inside one agent environment (Claude Code), whose tool use and sub-agent scheduling are part of what we measure.
We did not run a human evaluation.
The submission-grade mode was checked on three topics with automatic checks only, and its drafts are starting points for an author, not papers ready to submit.

\section{Conclusion}
\label{sec:conclusion}

\skill{} keeps the language model out of the path from a search result to a reference.
Its references come from search records by construction and carry fewer defective entries than the same model writing from memory and, after an audit of the verifier's labels, than the same agent working without it; none of its audited entries was invented. Its content leads same-model baselines under SurveyLens's cross judge and discipline rubric, though not under SurveyBench's default judge.
Its first version lost on structure. On DAS-Bench its lead over single-call baselines came mostly from writing more and from a study table its template requires, and its lead over the same agent without it is \cEightDM{} under the main judge and \cEightDX{} under the cross judge: on that benchmark, what the skill adds is mostly the provenance of its references.
Edits we made by hand from SkillRefiner's reading of the skill's traces left its outline scores on held-out SurveyLens topics no longer measurably below the baselines', kept its content lead and cost no more per survey. The scores had already shown the main weaknesses, and no human has judged whether the deeper outlines serve readers better.
The benchmarks reward length, saturate on content and check citations only partly, so a survey system is best read component by component, against a length-matched baseline, with its references checked against bibliographic records.
We release the skill, the prompts, and the evaluation and refinement scripts.

\bibliographystyle{plainnat}
\bibliography{refs}

\appendix
\section{Prompts}
\label{app:prompts}

\paragraph{Skill runs.} Every \skill{} session receives the prompt below. \texttt{<reading mode>} is ``\emph{[mode name]} (read the full text when it can be obtained, otherwise the abstract)'' for \textsc{Skill-Full} and ``\emph{[mode name]} (abstracts only: build the review from the search-result abstracts; do not fetch or parse full texts)'' for \textsc{Skill-Abs}. In the actual prompt, \emph{[mode name]} is the skill's own name for the reading mode, which is written in Chinese; the English gloss that follows it is part of the prompt verbatim.

\begin{lstlisting}
Use the academic-literature skill to write a comprehensive academic survey of the field on the topic:

"<topic>"

Run settings (this is a non-interactive batch run; nobody can answer questions, so never call AskUserQuestion):
- Reading mode: <reading mode>
- Scope: a comprehensive survey of the field, not a quick scan.
- Language: English.
- Output directory: <run dir>/review
Finish only when the rendered review is at <run dir>/review/literature.md.
\end{lstlisting}

\paragraph{The agent without the skill.} \textsc{NoSkill-Agent} sessions (\cref{sec:noskill}) run with a configuration that holds no skill and registers the search service's \texttt{quick\_search} and \texttt{deep\_search} as tools, and receive:

\begin{lstlisting}
Write a comprehensive academic survey of the field on the topic:

"<topic>"

You can search the scholarly literature with the WisPaper tools (quick_search and deep_search), which are available to you through MCP.

Run settings (this is a non-interactive batch run; nobody can answer questions, so never call AskUserQuestion):
- Reading mode: <reading mode>
- Scope: a comprehensive survey of the field, not a quick scan.
- Language: English.
- Output: write the survey as Markdown to <run dir>/review/literature.md. Cite works in the text with numbers in square brackets, e.g. [3] or [2, 7]. End with a section "## References" that lists every cited work as one numbered entry in the form: [n] Authors. *Title.* Venue, Year. DOI or arXiv URL.
Finish only when the survey is at <run dir>/review/literature.md.
\end{lstlisting}

\paragraph{Naive RAG baselines.} Both baselines send one request with the prompt below; papers are numbered in retrieval order.

\begin{lstlisting}
You are writing a comprehensive academic survey of the field on the topic:

"<topic>"

Use ONLY the <n> papers listed below. Cite them with their list numbers in square brackets, e.g. [3] or [2, 7]. Do not cite anything else and do not write a reference list; it is added automatically.

Write the survey in English Markdown: a title, an abstract, an introduction, thematic sections organized by the field's main research questions, a critical discussion, open problems and future directions, and a conclusion. Synthesize across papers rather than summarizing them one by one.

Papers:
<numbered list: title (authors; venue, year) and abstract>
\end{lstlisting}

\section{Judge attempts}
\label{app:retries}

Each evaluation item is one condition, topic and judge; there are 364 items (six \dsflash{} runs, three of \textsc{Skill-Full} and one each of \textsc{Skill-Abs}, \textsc{NaiveRAG-Own} and \textsc{NaiveRAG-Pool}, plus the two-topic \opus{} pilot; 30 topics; two judges), all judged on \nElevenSkillJudged{} (dates here are UTC+8).
\nRetried{} items needed more than one attempt for at least one metric family: \nRetriedTwo{} succeeded on the second attempt and \nRetriedMore{} needed between 3 and \maxAttemptsUsed{} attempts.
No item failed six times.
\textsc{NaiveRAG-Pool-Long}, judged on \nElevenPoolLongJudged{} (60 items), is not in these counts; \lmRetried{} of its items needed a second attempt. Its protocol mentioned three attempts; it ran under the same six-attempt rule as every other condition. \textsc{NoSkill-Agent}, judged on \nElevenNoSkillDate{} after the internal review (60 items), is not in these counts either; \cEightRetried{} of its items needed more than one attempt, none more than \cEightMaxAttempt{}.
The failures were of three kinds: output that was not valid JSON; output that began with a prose audit and ran out of tokens before the JSON; and, for \BSC{}, output in a different schema.
The last kind is not reported as a failure by the released evaluator: its validator fills a missing score with 1 and marks the result as successful.
We detect it on our side (all four rationales empty), count it as a failed attempt, and repeat the request; this affected five \BSC{} judgments across both judges and three conditions.

\section{Run incidents}
\label{app:incidents}

Rules for failures were fixed before they were applied and hold for every topic and condition.
A skill session that ended with a gateway API error was rerun from scratch; this happened four times, each an ``upstream idle timeout''.
At one point the generation host ran out of disk space, and in the same interval one agent deleted temporary files with a wildcard that matched the files of the other concurrent sessions, which all ran under one user.
The six sessions running at that moment were discarded and rerun; from then on each session had its own temporary directory, and we found no other cross-session command in any run.
For \textsc{NaiveRAG-Own}, a search returning fewer than 10 papers was repeated once (one topic), and a generation returning no text was repeated once with the same retrieval (the same topic).
Two surveys contained inline math that Pandoc could not typeset; for any survey whose PDF fails to compile we re-render with dollar-math disabled, which shows the math as literal text.
Failed sessions and first attempts are kept for inspection.

\section{SurveyLens details}
\label{app:surveylens}

\paragraph{Withholding the human survey.}
For each topic, the human survey that SurveyLens pairs with it is withheld from our systems in three ways: a filter in the search client drops it from every result list (matched on DOI, arXiv identifier or normalized title, including title variants), a hook blocks any web fetch or shell command that names it, and a post-hoc audit reads every session.
Across \slAuditRuns{} skill sessions the filter removed \slAuditFiltered{} search hits and the hook blocked \slAuditBlocked{} fetch; no ledger, reference list or evidence file contains the survey (\slAuditCited{} hits).
One leak occurred during the run and was repaired: our title cleaning stripped a leading ``Review'' from a title that begins with that word, the filter missed the survey, and the skill cited it on one topic.
We fixed the title lists, regenerated that topic and its pool baseline, and re-audited all runs.

\paragraph{Deviations.}
The benchmark's configured judge is served by our gateway only as its instruction-tuned 2507 release.
The discipline rubric's criteria were regenerated with the released scripts, one of which we restored from the repository history.
For one of the nine systems, the Biology outputs are a byte copy of its Business outputs and are excluded.
A few released inputs, the outlines of two AutoSurvey surveys and the reference list of one human-written survey, are longer than the judge's context window and go unscored in some configurations; the counts per configuration are in the release.
Every topic has one generation run per condition.

\section{SurveyBench results}
\label{app:surveybench}

On SurveyBench's 20 topics, with the human reference survey withheld as above, \cref{tab:sb} gives \textsc{Skill-Full} minus the same-model baselines for content and outline.

\begin{table}[t]
\centering
\caption{\textbf{SurveyBench, 20 topics:} \textsc{Skill-Full} minus the same-model baselines, paired over topics, with 95\% bootstrap CIs.}
\label{tab:sb}
\small
\begin{tabular}{@{}llcc@{}}
  \toprule
  Judge & Comparison & Content & Outline \\
  \midrule
  \multirow{2}{*}{\texttt{gpt-4o-mini} (3 passes)} & $-$ \textsc{NaiveRAG-Own} & \sbGContentDOwn{} [\sbGContentDOwnLo, \sbGContentDOwnHi] & \sbGOutlineDOwn{} [\sbGOutlineDOwnLo, \sbGOutlineDOwnHi] \\
   & $-$ \textsc{NaiveRAG-Pool} & \sbGContentDPool{} [\sbGContentDPoolLo, \sbGContentDPoolHi] & \sbGOutlineDPool{} [\sbGOutlineDPoolLo, \sbGOutlineDPoolHi] \\ \addlinespace
  \multirow{2}{*}{\slcrossjudge{} (2 passes)} & $-$ \textsc{NaiveRAG-Own} & \sbQContentDOwn{} [\sbQContentDOwnLo, \sbQContentDOwnHi] & \sbQOutlineDOwn{} [\sbQOutlineDOwnLo, \sbQOutlineDOwnHi] \\
   & $-$ \textsc{NaiveRAG-Pool} & \sbQContentDPool{} [\sbQContentDPoolLo, \sbQContentDPoolHi] & \sbQOutlineDPool{} [\sbQOutlineDPoolLo, \sbQOutlineDPoolHi] \\
  \bottomrule
\end{tabular}
\end{table}

The outline is lower under both judges. Content is below both baselines under \texttt{gpt-4o-mini}; under \slcrossjudge{} it is ahead of \textsc{NaiveRAG-Own} and level with \textsc{NaiveRAG-Pool}.
SurveyBench thus shows v1's structural weakness, and its content result depends on the judge.
The first public version of this report did not include SurveyBench: we left it out after seeing that its result did not favor the skill.
We include it here because a reader comparing survey systems needs it, and because the refinement in \cref{sec:refine} used its traces and held out four of its topics.

\section{Protocols and deviations}
\label{app:protocols}

Each protocol was written before its outputs existed, with the exceptions listed below. Deviations are listed with what changed and when, relative to the results.
The protocol files and their dated change logs are in the release, under \texttt{protocols/} and \texttt{refinement/}. We published the release after the experiments, so its commit history does not date the protocols; the dates below are our own record.

\paragraph{Decision rules.}
Every comparison is paired over topics, with a bootstrap 95\% CI (10{,}000 resamples, seed 0).
\begin{itemize}[leftmargin=1.5em,itemsep=1pt,topsep=2pt]
  \item \emph{Length-matched baseline} (written 2026-10-02). Primary: \textsc{Skill-Full} minus \textsc{NaiveRAG-Pool-Long} on the DAS-Bench total, per judge. A CI lower bound above 0 under both judges keeps the claim that the gain over the same papers comes from the procedure; a CI that contains 0 under either judge means the gain cannot be separated from length; an upper bound below 0 under either judge means the baseline scores higher. The baseline counts as length-matched if the median ratio of its body length to the target lies in [0.85, 1.15].
  \item \emph{Reference integrity} (2026-10-02). Primary: the per-survey share of defective entries (metadata errors plus not-found entries, over checked entries), \textsc{Skill-Full} minus each baseline. A CI upper bound below 0 means fewer defective references than that baseline; a CI that contains 0 means no measurable difference; a lower bound above 0 is reported as more.
  \item \emph{SurveyLens} (2026-10-01). Primary: the generic rubric under the benchmark's configured judge; secondary: the discipline rubric; one cross judge. No decision rule; the protocol commits to reporting the results whatever they show.
  \item \emph{SurveyBench} (2026-09-30). Conditions, judges and metrics; no decision rule.
  \item \emph{Refinement labels} (2026-10-04, before any trace was converted): the rule of \cref{sec:refine-corpus}.
  \item \emph{Held-out tests} (2026-10-04; v2 before any v2 run, v3 before any v3 run with the v2 rule unchanged): the rule of \cref{sec:refine-results}. The \hoDas{} DAS-Bench and \hoSb{} SurveyBench topics get per-topic differences and means, without intervals.
  \item \emph{The same agent without the skill} (2026-10-07, after the internal review and before any run). Primary: \textsc{Skill-Full} minus \textsc{NoSkill-Agent} on the DAS-Bench total, per judge. A CI lower bound above 0 under both judges means the skill adds to the same agent; a CI that contains 0 under either judge means no measurable difference under that judge; an upper bound below 0 means the agent alone scores higher. Reference integrity, a secondary outcome, is read as in the label audit of \cref{sec:integrity}.
  \item \emph{Heading-depth control} (2026-10-07, before any edit or judgment). Primary: v1-split minus v1 on the SurveyLens outline score under the benchmark's judge. A CI lower bound above 0 means mechanical heading depth raises the score; a CI that contains 0 means it does not.
\end{itemize}

\paragraph{SurveyLens.}
The protocol's primary measure was the generic rubric under the benchmark's configured judge. When that judge gave one of the nine systems full marks on outline and content for all 100 surveys, we recorded a switch to the cross judge for outline and content; 25 minutes later we returned to the protocol, with the cross judge as a robustness check. At that point the configured judge had scored two skill surveys in a pipeline test, the cross judge none, and no baseline survey had been scored.
One topic's withheld survey leaked through a title-cleaning error (\cref{app:surveylens}); that skill run and the baseline built from its pool were regenerated before the final analysis.

\paragraph{SurveyBench.}
The protocol fixed conditions, judges and metrics before generation; the two same-model baselines were added after the skill's generation had started and before any survey was judged.
The first public version of this report left SurveyBench out after we had seen its result, against the commitment of \cref{sec:eval} to report every pre-registered result. This version reports it in full (\cref{app:surveybench}).

\paragraph{Corrections and analyses after an internal review.}
Four analyses and two experiments were added after an internal review of this report; for each we wrote down what it would compute, and how its result would be read, before computing it. Other numbers added after the reviews had no written plan and are marked exploratory where they appear: the \opus{} pilot scores (\cref{sec:discussion}), the correlations of papers cited with citation balance (\cref{sec:ablation}) and of arXiv coverage with \BSC{} (\cref{fig:coverage}), the criterion split and family intervals of the agent comparison, and the intervals on invented references (\cref{sec:noskill}). The experiments, the agent without the skill (\cref{sec:noskill}) and the heading-depth control (\cref{sec:refine-results}), have their decision rules above. In the first, one session ended with a gateway error and was rerun once; a sync loop left from the earlier runs also converted the sessions under a wrong method name and had them judged, and that copy was set aside unread. Before any judgment of the second, we fixed two errors in the script that made the heading edits. Its check that the body text was unchanged compared v1-split with third-level headings removed against v1 with them kept, so three v1 surveys that already had a few failed it although their edits were correct; and v3-flat missed headings that sat on the line right after another heading or right above their paragraph. The plans, scripts, auditor outputs and results are in the release under \texttt{evaluation/review\_followup/}.
The first splits the length-matched comparison by criterion (\cref{sec:lengthmatched}, lower rows of \cref{tab:lm}).
The second re-checks every delivered DAS-Bench survey of the skill against its ledger (\cref{sec:process}). It found an error in our process statistics: the earlier version of \cref{tab:process} counted a session as failing its final \texttt{check} when the log did not show ``hard failures: 0'', and the parser recognized only one way of calling the script. It missed calls through a shell variable and outputs the agent had filtered, and so counted \cSevenFlagged{} sessions as failures; all \cSevenSessions{} pass when \texttt{check} is re-run. The warning counts in that table now come from the same re-run.
The third audits the reference verifier's labels on a stratified sample (\cref{sec:integrity}). The fourth traces the figures in the skill's prose to its evidence files and, for a sample of sentences, to the cited papers (\cref{sec:integrity}). Its baseline sample is smaller than planned, \cFourClaimsPool{} sentences, because \textsc{NaiveRAG-Pool} rarely writes a sentence that cites one paper and states a figure; we report it as drawn. Both audits were done by LLM agents with web and bibliographic search, as was the first audit of the reference-integrity study, which an earlier version of this report called a hand audit.
The ledger code changed twice during the DAS-Bench runs: a fix that strips view suffixes such as \texttt{.abstract} from bioRxiv DOIs, then a clean-up of markup and line breaks in titles. Both change how a record is printed, one of them the printed DOI, but not which records a survey cites. The re-check accepts a file that any of the three versions renders; the middle version is the first with the suffix fix and without the clean-up, which we rebuilt from the other two.
The figure-and-table and reference-presentation scores quoted in \cref{sec:lengthmatched} were from the skill's first run; they are now the mean of its three runs, as for every other \textsc{Skill-Full} number.

\paragraph{Length-matched baseline.}
A single call with a word target reached at least 85\% of the target on one of three pilot topics, so, as the protocol fixed in advance, the baseline switched to an outline call plus one call per section. Before any score existed, we corrected the protocol's bootstrap seed to the one the existing analysis code uses, and added a rule that cuts a section at a stray reference heading.

\paragraph{Length-matched judging.}
The protocol named three judge attempts; the evaluation used the six-attempt rule applied to every condition (\cref{app:retries}).

\paragraph{Reference integrity.}
Before the comparison was run: DBLP was dropped (it serves a bot challenge to scripts); arXiv lookups moved from the arXiv API, which rate-limited every request, to DataCite, the registry of arXiv DOIs; OpenAlex was dropped when its anonymous quota ran out after eleven \textsc{Skill-Full} surveys had been checked with it and no baseline survey had, and those eleven were re-checked without it; twelve \textsc{NoRAG} outputs that the output limit had cut off were regenerated with a higher limit.
After seeing results, we found and fixed two errors in the verifier, the first by reading the skill's error entries and the second while counting identifiers that resolve to nothing: the field extractor split author names into tokens (version 2), and it composed DOIs from publisher URLs (version 3, identifiers must appear in the entry verbatim).
\textsc{Skill-Full} minus \textsc{NoRAG}, defective entries, by verifier version: \ciVerOneNoRag{} [\ciVerOneNoRagLo, \ciVerOneNoRagHi], \ciVerTwoNoRag{} [\ciVerTwoNoRagLo, \ciVerTwoNoRagHi], \ciVerThreeNoRag{} [\ciVerThreeNoRagLo, \ciVerThreeNoRagHi] points; minus \textsc{Pool-Free}: \ciVerOnePoolFree{}, \ciVerTwoPoolFree{}, \ciVerThreePoolFree{}. The main text reports version 3.

\paragraph{Refinement.}
Embeddings came from \texttt{text-embedding-3-small} instead of the method's default local model, at our choice of infrastructure. The merged skill was not used (\cref{sec:refine-found}). We wrote \texttt{fill} after seeing v2's results on the held-out topics; the v3 protocol records this before any v3 run. The first v3 build of the ledger script started from an older copy of the script than the one the runs used; it was replaced by the correct base plus \texttt{fill} before any v3 run reached rendering.

\paragraph{Submission-grade mode (no protocol).}
The generation script deleted every image under the review directory after a session, figures included; the checks count a figure when the session log shows it written, and the script now keeps the figures directory. Two errors in the check script (a section-extraction pattern and a capture group) were fixed before the iteration-1 results were reported; both affected every run alike.

\section{Edits applied from the refinement}
\label{app:refine-edits}

\Cref{tab:edits} lists the seven edits that made v2, each with the clusters behind it (cluster sizes in parentheses), and the step added for v3.

\begin{table}[t]
\centering
\caption{\textbf{Edits applied from SkillRefiner's proposals.} E1--E7 make v2; \texttt{fill} makes v3.}
\label{tab:edits}
\small
\begin{tabular}{@{}p{0.6cm}p{6.6cm}p{5.6cm}@{}}
  \toprule
  & Edit (v2) & Source clusters (traces) \\
  \midrule
  E1 & a probe search before the parallel search round & successes: preflight probe (7, 5, 4) \\
  E2 & the coverage audit written as a per-facet table & successes: coverage audit (12) \\
  E3 & a selection manifest after curation & successes: manifest after ingest (8, 4, 4) \\
  E4 & truncated abstracts checked in abstract-only mode & failures: snippet-driven reviews (5) \\
  E5 & a hierarchical outline and claim map locked before drafting & failures: no claim map (7); structure after retrieval (4, 3, 3); flat outlines (2, 2, 3) \\
  E6 & template: introduction first with the bottom line, subsections, comparison tables, conclusion, study table in an appendix & failures: front matter as top-level sections (10, 3, 3, 2); flat outlines (3, 2, 2) \\
  E7 & quality bar: heading depth, comparison tables, spread of citations & failures: table-heavy, recall-first reviews (5); reuse of a few papers (2, 2) \\
  \midrule
  v3 & \texttt{fill}: missing venues from CrossRef before rendering & held-out cross-judge regression of v2 \\
  \bottomrule
\end{tabular}
\end{table}

Held-out topics. DAS-Bench: 002, 006, 010, 013, 025, 026. SurveyLens: sl003, sl008, sl013, sl017, sl026, sl030, sl034, sl040, sl042, sl044, sl053, sl055, sl065, sl067, sl073, sl074, sl082, sl084, sl093, sl097. SurveyBench: sb02, sb08, sb12, sb14.

\section{Examples from one topic}
\label{app:examples}

All text below is verbatim from the delivered files of DAS-Bench topic 013, which \cref{sec:main} discusses, except that the abstract field of the ledger record is cut and one line written in Chinese is shown in translation.
The record and the evidence file belong to the first paper the v1 survey cites; the filled entry is the first cited paper in v3's ledger whose venue \texttt{fill} completed.

\paragraph{A ledger record} (v1, \texttt{citations.jsonl}). The search record has no venue, so the reference prints the placeholder.
\begin{lstlisting}[literate={§}{{\S}}1 {—}{{---}}1 {–}{{--}}1 {ü}{{\"u}}1 {ρ}{{$\rho$}}1 {…}{{...}}1 {é}{{\'e}}1 {×}{{$\times$}}1 {≈}{{$\approx$}}1 {→}{{$\to$}}1]
{
 "event": "add",
 "key": "wp:856fa5",
 "record": {
  "title": "Conservative q-learning for offline reinforcement learning",
  "authors": [
   "A Kumar",
   "A Zhou",
   "G Tucker"
  ],
  "venue": null,
  "year": 2020,
  "doi": null,
  "arxiv_id": null,
  "url": "https://proceedings.neurips.cc/paper_files/paper/2020/hash/0d2b2061826a5df3221116a5085a6052-Abstract.html",
  "abstract": "… when training on complex and multi-modal data distribution ..."
 },
 "provenance": {
  "source": "wispaper-search",
  "file": "g1.json"
 },
 "ts": "2026-09-29T11:56:07.467747+00:00"
}
\end{lstlisting}

\paragraph{The start of that paper's evidence file} (v1, \texttt{evidence/wp:856fa5.md}). Its second line, which the file writes in Chinese, records that the reader worked from the full text.
\begin{lstlisting}[literate={§}{{\S}}1 {—}{{---}}1 {–}{{--}}1 {ü}{{\"u}}1 {ρ}{{$\rho$}}1 {…}{{...}}1 {é}{{\'e}}1 {×}{{$\times$}}1 {≈}{{$\approx$}}1 {→}{{$\to$}}1]
# wp:856fa5 — Conservative Q-Learning for Offline Reinforcement Learning
**Source: full text**

## Compact facts
- Approach/model: Conservative Q-learning (CQL), a Q-value regularizer added to standard Bellman error; two variants CQL(H) (logsumexp/soft-maximum under uniform prior) and CQL(ρ) (expectile-weighted Q training); instantiable as Q-learning or actor-critic (SAC/Q-learning base).
- Setting/data: D4RL (gym locomotion, AntMaze, Adroit 24-DoF hand, Franka kitchen 9-DoF), discrete Atari (Pong, Breakout, Qbert, Seaquest, Asterix) from DQN-replay dataset. Simulated only.
- Headline result: On complex D4RL datasets CQL outperforms prior methods by 2-3x; hopper-random-expert CQL(H) 110.5 vs best baseline SAC 53.0 (Table 1); AntMaze large-play CQL(H) 15.8 vs 0.0 for all baselines (Table 2).

## Quantitative claims (quoted, with locations)
- "often learning policies that attain 2-5 times higher final return" — Abstract
- "on datasets that combine multiple policies ... CQL outperforms prior methods by large margins, sometimes as much as 2-3x" — Section 6
- "2-9x those of the next best offline RL method" on Adroit — Section 6
\end{lstlisting}

\paragraph{Rendered references.} Two v1 entries, the first with the venue placeholder and the second with a venue string scraped from a repository page, and one v3 entry whose venue \texttt{fill} completed from CrossRef, followed by the ledger event that records the fill.
\begin{lstlisting}[literate={§}{{\S}}1 {—}{{---}}1 {–}{{--}}1 {ü}{{\"u}}1 {ρ}{{$\rho$}}1 {…}{{...}}1 {é}{{\'e}}1 {×}{{$\times$}}1 {≈}{{$\approx$}}1 {→}{{$\to$}}1]
[1] A Kumar, A Zhou, G Tucker. *Conservative q-learning for offline reinforcement learning.* [venue unavailable], 2020. https://proceedings.neurips.cc/paper_files/paper/2020/hash/0d2b2061826a5df3221116a5085a6052-Abstract.html
[3] Nico Gürtler, et al. *Benchmarking offline reinforcement learning on real-robot hardware.* arXiv (Cornell University), 2023. https://doi.org/10.48550/arxiv.2307.15690
[13] C Chi, et al. *Diffusion policy: Visuomotor policy learning via action diffusion.* The International Journal of Robotics Research, 2025. https://doi.org/10.1177/02783649241273668
\end{lstlisting}
\begin{lstlisting}[literate={§}{{\S}}1 {—}{{---}}1 {–}{{--}}1 {ü}{{\"u}}1 {ρ}{{$\rho$}}1 {…}{{...}}1 {é}{{\'e}}1 {×}{{$\times$}}1 {≈}{{$\approx$}}1 {→}{{$\to$}}1]
{
 "event": "revise",
 "key": "wp:77e9c3",
 "reason": "filled missing venue from CrossRef",
 "superseded": {
  "venue": null
 },
 "provenance": {
  "source": "crossref",
  "doi": "10.1177/02783649241273668"
 },
 "ts": "2026-10-04T07:54:15.502711+00:00"
}
\end{lstlisting}

\paragraph{Outlines.} The headings of the v1 survey, the v3 survey and \textsc{NaiveRAG-Pool}'s survey on the same topic.
\begin{lstlisting}[literate={§}{{\S}}1 {—}{{---}}1 {–}{{--}}1 {ü}{{\"u}}1 {ρ}{{$\rho$}}1 {…}{{...}}1 {é}{{\'e}}1 {×}{{$\times$}}1 {≈}{{$\approx$}}1 {→}{{$\to$}}1]
% v1
# Offline and Preference-Based Reinforcement Learning for Robotics
## TL;DR
## Introduction
### Reading basis
## At a glance
## §2 Does offline RL actually beat behavior cloning on robot data?
## §3 What is the minimal recipe, and what does pessimism cost?
## §4 How do preferences become policies, and should the reward model exist?
## §5 What does it cost to leave the dataset?
## §6 Can language and vision-language models specify rewards without preferences?
## §7 Critical assessment
## §8 Gaps and future directions
\end{lstlisting}
\begin{lstlisting}[literate={§}{{\S}}1 {—}{{---}}1 {–}{{--}}1 {ü}{{\"u}}1 {ρ}{{$\rho$}}1 {…}{{...}}1 {é}{{\'e}}1 {×}{{$\times$}}1 {≈}{{$\approx$}}1 {→}{{$\to$}}1]
% v3
# Offline and Preference-Based Reinforcement Learning for Robotics: A Survey of the Field
## Introduction
## 1. Offline RL: why it is hard, and what the algorithmic families actually do
### 1.1 The distributional-shift problem is not a data problem
### 1.2 Value pessimism and conservatism
### 1.3 Behavior constraints and the weighting family
### 1.4 What the offline-RL evidence base does and does not support
## 2. Changing the policy class: sequence models and generative policies
### 2.1 The return-conditioned supervised framing
### 2.2 Stitching, and when the advantage actually flips
### 2.3 Diffusion and generative policies for visuomotor control
## 3. Preference-based RL: learning the reward from human comparisons
### 3.1 The Bradley–Terry pipeline and its origins
### 3.2 Query efficiency: pre-training, pseudo-labels, and exploration
### 3.3 Do we model the human correctly?
### 3.4 Where preference learning breaks
## 4. Offline preference-based RL: the intersection
### 4.1 What changes at the intersection
### 4.2 Benchmarks and the limits of the empirical evidence
### 4.3 Comparison table
## 5. Robots in the loop: benchmarks, real hardware, and the data-centric turn
### 5.1 Does offline RL work on real robots?
### 5.2 Making it practical: tuning, pre-training, and real-time systems
### 5.3 Datasets, benchmarks, and the scaling turn
### 5.4 Real-robot results at a glance
## 6. The new stack: foundation-model rewards, and the limits
### 6.1 Language and vision-language reward specification
### 6.2 General-purpose robot reward models
### 6.3 Reward hacking and overoptimization
### 6.4 The residual bottlenecks
## Critical assessment
## Open problems and future directions
## Conclusion
## Appendix: Study characteristics
\end{lstlisting}
\begin{lstlisting}[literate={§}{{\S}}1 {—}{{---}}1 {–}{{--}}1 {ü}{{\"u}}1 {ρ}{{$\rho$}}1 {…}{{...}}1 {é}{{\'e}}1 {×}{{$\times$}}1 {≈}{{$\approx$}}1 {→}{{$\to$}}1]
% NaiveRAG-Pool
# Offline and Preference-Based Reinforcement Learning for Robotics: A Survey
## Abstract
## 1. Introduction
## 2. Foundations and Taxonomy
### 2.1 Offline RL as Data-Driven Control
### 2.2 Preference-Based RL as Objective Learning
### 2.3 Robotics-Specific Constraints
## 3. Thematic Research Questions
### 3.1 When Should Robots Use Offline RL Rather Than Behavior Cloning?
### 3.2 How Can Offline Policies Be Safely Fine-Tuned Online?
### 3.3 How Can Heterogeneous and Suboptimal Robot Data Be Exploited?
### 3.4 How Can Rewards Be Inferred from Human Preferences?
### 3.5 How Can Foundation Models Scale Preference and Reward Learning?
### 3.6 How Can Offline and Preference-Based RL Be Made Safe and Robust?
### 3.7 What Benchmarks, Datasets, and Evaluation Protocols Are Needed?
## 4. Critical Discussion
## 5. Open Problems and Future Directions
## 6. Conclusion
\end{lstlisting}

\end{document}